\documentclass[letterpaper]{article}
\usepackage{aaai2027}
\usepackage[hyphens]{url}
\usepackage{graphicx}
\usepackage{natbib}
\usepackage{caption}
\usepackage{booktabs}

\nocopyright

\newcommand{\srcReadWords}{173}
\newcommand{\srcReadFKGL}{9.4}
\newcommand{\srcReadLit}{23}

\newcommand{\contentOnlyGR}{57.5}

\newcommand{\fbOnlyGR}{2}
\newcommand{\rsOnlyGR}{9}
\newcommand{\pMcGR}{0.07}

\newcommand{\fixNTooShortGR}{24}
\newcommand{\fixFbTooShortGR}{4}
\newcommand{\fixRsTooShortGR}{11}

\newcommand{\firstGM}{57.5}

\newcommand{\genFbGM}{1.7}

\newcommand{\leakAnyNGM}{0}

\newcommand{\AudAccNGM}{26}
\newcommand{\AudAccKGM}{8}

\newcommand{\firstQR}{10}

\newcommand{\escQR}{82.5}
\newcommand{\gainQR}{7.5}

\newcommand{\genFbQR}{2.8}

\newcommand{\escQM}{40}

\newcommand{\leakAnyNQM}{4}

\newcommand{\AudAccNQM}{20}
\newcommand{\AudAccKQM}{1}

\newcommand{\firstLR}{40}

\newcommand{\fbLR}{85}
\newcommand{\rsLR}{65}
\newcommand{\escLR}{15}
\newcommand{\gainLR}{45}

\newcommand{\contentOnlyLR}{50}

\newcommand{\fbOnlyLR}{10}
\newcommand{\rsOnlyLR}{2}
\newcommand{\pMcLR}{0.04}

\newcommand{\firstLM}{40}

\newcommand{\escLM}{17.5}

\newcommand{\leakAnyNLM}{3}

\newcommand{\AudAccNLM}{28}
\newcommand{\AudAccKLM}{9}

\newcommand{\poolFbR}{44.2}
\newcommand{\poolRsR}{42.5}
\newcommand{\poolEscR}{55.8}

\newcommand{\poolClusterPR}{0.85}

\newcommand{\poolFbM}{71.7}
\newcommand{\poolRsM}{60}
\newcommand{\poolEscM}{28.3}
\newcommand{\poolFbOnlyM}{21}
\newcommand{\poolRsOnlyM}{7}
\newcommand{\poolClusterPM}{0.036}

\newcommand{\poolAudAccNR}{53}
\newcommand{\poolAudAccKR}{5}

\newcommand{\poolAudAccNM}{74}
\newcommand{\poolAudAccKM}{18}

\newcommand{\poolAudFirstKM}{10}
\newcommand{\poolAudFirstNM}{50}
\newcommand{\poolAudFixedKM}{8}
\newcommand{\poolAudFixedNM}{24}

\newcommand{\ctlIdentityN}{40}
\newcommand{\ctlIdentityK}{40}

\newcommand{\ctlPlantedN}{40}
\newcommand{\ctlPlantedK}{37}

\newcommand{\solverAccN}{40}
\newcommand{\solverAccK}{34}

\title{How Much Review Is Left for the Teacher? Checkable Rules for\\Small Offline Models That Adapt Reading and Math Materials}
\author{
    Jack Liu,
    Wen Huang,
    Jiaqi Liu
}
\affiliations{
    Independent Researcher, USA
}

\begin{document}

\maketitle

\begin{abstract}
Agentic AI tools could help K--12 teachers adapt reading passages and math word problems for learners with dyslexia and dyscalculia. In low-resource schools, such a tool may have to run offline on a shared laptop, so it would need a small model. We ask how much review work such a tool leaves for the teacher. We turn rules that a teacher could state in plain words, such as ``at most 15 words per sentence'' or ``keep every number'', into automatic checks. The agent checks its own output, revises it using the failed checks, and sends what it still cannot fix to the teacher. We tested three open models with 1 to 3 billion parameters on a laptop, each on 40 reading passages and 40 word problems from public benchmarks. We set the rules ourselves and no teachers took part. After up to two revisions, the checks still left \escLR\%--\escQR\% of reading items and \escLM\%--\escQM\% of math items for the teacher, depending on the model. In math, more items passed with feedback from the checks than with a plain retry; in reading, the models differed. Some accepted items were still wrong. A larger local model, used as an auditor, got a different answer on \poolAudAccKM{} of \poolAudAccNM{} accepted rewrites of math problems it had solved, and flagged \poolAudAccKR{} of \poolAudAccNR{} accepted reading rewrites. A teacher would still need to spot-check accepted items.
\end{abstract}

\section{Introduction}

Learners with a specific learning disorder (SLD) in reading or mathematics, such as dyslexia or dyscalculia \citep{apa2013dsm5}, may need adapted materials. For them, texts can use shorter sentences and more common words, and word problems can use wording that does not get in the way of the math. Readers with dyslexia read faster when texts use more frequent words and understand more when they use shorter words \citep{rello2013dyslexia}. Style guidance for dyslexia asks for short, simple sentences \citep{bda2023style}. The wording of a math problem also affects how students score on it \citep{abedi2001language}.

Language models can simplify text and aim it at a reading level \citep{kew2023bless,farajidizaji2024readability,malik2024tarzan,mo2024expertease}. They can also write easy-to-read text for people with cognitive impairments \citep{ledoyen2025etr}, and a recent review covers AI tools for dyslexia in education \citep{dabaghi2026dyslexia}. Concurrent work adapts educational texts for readers with dyslexia using large cloud models. In its interviews, dyslexic adults and specialists stressed that a lighter reading load must not cost accuracy \citep{yu2026dftgen}.

In low-resource settings, internet access is often poor. In 2020, two thirds of the world's school-age children had no internet connection at home \citep{unicef2020connectivity}. A recent survey names offline use and privacy as reasons to run models on the device, and describes the trade-offs among accuracy, speed, memory and energy \citep{cheng2027ondevice}. On a shared laptop, this means a small open model \citep{gemma2025,qwen3_2025,llama3_2024,liu2024mobilellm}. When prompted, open 7B models control text difficulty less well than GPT-4 \citep{malik2024tarzan}, and simplification can drop or change facts \citep{devaraj2022factuality}.

Guidance on AI in education asks that humans stay in charge \citep{unesco2023genai,oet2023ai}. Work in K--12 classrooms argues for designing AI tools with teachers so the two complement each other \citep{holstein2019codesign,holstein2022complementarity}. Systems that act with less supervision can weaken human control \citep{chan2023agentic}. A teacher needs to know which adapted materials can go to students without a close read, and how many need checking.

We test a simple design. Rules that a teacher could state in plain words become automatic checks (Table~\ref{tab:rules}). The agent checks its own output, revises it using the specific failures, and sends what it still cannot fix to the teacher. Models can revise outputs from feedback \citep{madaan2023selfrefine}. Self-critique alone often does not help, but feedback from external tools does \citep{huang2024selfcorrect,gou2024critic}. The design follows work on handing hard cases to a human expert \citep{geifman2017selective,mozannar2020defer}.

We run this design on a laptop with three open models of 1 to 3 billion parameters. There are two tasks, both on benchmark texts: adapting K--12 reading passages for a learner with dyslexia, and rewording math word problems for a learner with dyscalculia. We measure (1) how often each model meets the rules on the first try, (2) whether feedback from the checks helps more than a plain retry and (3) how many items are left for the teacher. With an independent audit, we also estimate (4) how often outputs that pass every check still change the meaning. We set the rules ourselves and no teachers took part. The results give a starting point for co-design with teachers.

\section{Rules, Checks and the Agent Loop}

\begin{table}[t]
\centering
\small
\setlength{\tabcolsep}{3pt}
\begin{tabular}{@{}p{0.40\columnwidth}p{0.47\columnwidth}c@{}}
\toprule
Rule given to the model & Automatic check & Task \\
\midrule
Every sentence has at most 15 words & Count the words in each sentence & both \\
Grade 6 level or easier & Flesch--Kincaid grade $\le 6$ & read \\
Keep every name and number & Every numeral, and every capitalized word that does not start a sentence, appears in the output & read \\
Keep about the same content & Output has at least 60\% as many words as the source & read \\
Keep every number exactly & Every number, as numeral or word (two to ninety, hundred, thousand), appears & math \\
Do not add numbers, steps or the answer & No number in the output that is not in the source & math \\
Keep the question & Output contains a question mark & math \\
\bottomrule
\end{tabular}
\caption{Rules a teacher might set, and the checks that approximate them. ``read'': passages for a learner with dyslexia; ``math'': word problems for a learner with dyscalculia.}
\label{tab:rules}
\end{table}

We chose the rules in Table~\ref{tab:rules} as examples of what a teacher might ask for. Each check is a few lines of code, and each failure can be shown to the teacher as a plain sentence, such as ``this sentence has 22 words'' or ``the number 45 is missing''. The 15-word cap is our setting; the British Dyslexia Association suggests 60 to 70 characters per sentence \citep{bda2023style}, which is usually shorter. The prompt asks for text a grade-4 reader can handle, while the check allows up to grade 6 to leave room for error in the formula. The checks only approximate the rules. For example, the capitalized-word check is a rough stand-in for names and can flag words that are not names. The no-new-numbers rule also flags rewrites that start to solve the problem or reveal the answer, but not hints or steps that add no new number. Showing the answer takes a learning step away from the student, and when to do so is the teacher's decision.

\paragraph{Loop.} The agent is a fixed check--revise loop with no other tools. It writes an output, removes a leading line such as ``Here is the rewritten passage:'', and runs the checks. If a check fails, the agent gets a message listing each failure, such as a sentence that is too long or a missing number, and must write a full new version. It may revise up to twice. If the output still fails, the item goes to the teacher with the list of failed rules. We log every draft and check result, so it is clear why an item came back; such traces help find failures in agent systems \citep{sun2026runtime,wang2026riseharness}. Table~\ref{tab:example} shows one item in the loop. To test whether the feedback itself helps, we compare it with a plain retry: the original prompt with a new random seed, up to two times. Both start from the same first attempt, and each may try up to two more times, stopping once the output passes.

\begin{table}[t]
\small
\setlength{\tabcolsep}{3pt}
\begin{tabular}{@{}p{0.18\columnwidth}p{0.79\columnwidth}@{}}
\toprule
Original & John goes to the market and buys 3 goats for \$500 each and 2 cows for \$1500 each. How much money did he spend? \\
First try & John bought goats and cows at the market. He paid \$500 for each goat. He paid \$1500 for each cow. How much money did John spend in total? \\
Feedback & You left out these numbers from the original. Put them back: 2, 3 \\
Revision & John bought 2 goats and 3 cows. The goats cost \$500 each, and the cows cost \$1500 each. How much money did John spend altogether? \\
Outcome & Passes every check and is accepted. The numbers are back but swapped, so the answer is \$5500, not \$4500. The auditor flagged it. \\
\bottomrule
\end{tabular}
\caption{One math item going through the loop with Gemma~3 1B. Texts are verbatim; the feedback row shows the main line of the message.}
\label{tab:example}
\end{table}

\section{Study Setup}

\paragraph{Materials.} For reading, we drew 40 excerpts at random from the CommonLit Ease of Readability (CLEAR) corpus \citep{crossley2023clear}, which holds about 4,700 passages for grades 3 to 12 with difficulty scores based on teachers' judgments. The sampled excerpts average \srcReadWords{} words and a Flesch--Kincaid grade \citep{kincaid1975derivation} of \srcReadFKGL{}; \srcReadLit{} of the 40 are literature and the rest are informational texts. For math, we drew 40 problems at random from the GSM8K test set \citep{cobbe2021gsm8k}, each with a known numeric answer.

\paragraph{Models and hardware.} We used Gemma~3 1B \citep{gemma2025}, Qwen3 1.7B with thinking turned off \citep{qwen3_2025} and Llama~3.2 3B \citep{meta2024llama32}, in the 4-bit versions from Ollama \citep{ollama}, which take 0.8 to 2.0~GB on disk. All generation ran on one laptop (Apple M5, 32~GB memory) with no network calls. Sampling used temperature 0.7 with fixed seeds. The prompt states the rules in plain words (Table~\ref{tab:rules}). We do not report speed, because other work shared the laptop during the runs.

\paragraph{Audit.} A larger local model, Qwen3 8B, checks meaning; the agent never sees its verdicts. For math, the auditor solves the original problem and each rewrite. We say a rewrite changed the problem when the auditor solves the original correctly but gets a different answer on the rewrite. For reading, the auditor compares the original with the rewrite and answers OK or PROBLEM, where PROBLEM means a changed or added fact or a missing main idea. As controls, it judged each original paired with itself (expected OK) and with a copy that contains one planted false sentence (expected PROBLEM). These are machine judgments, so we treat them as estimates. Some model judges react to wording that adds no content \citep{zhou2026style}, and the judging rule alone can shift a result \citep{wang2026judgment}.

\section{Results}

\begin{figure*}[t]
\centering
\includegraphics[width=\textwidth]{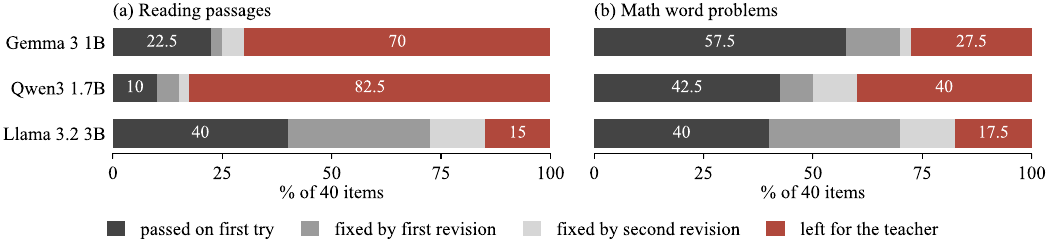}
\caption{What happens to each item in the check--revise--escalate loop, by model and task (40 items per bar). Red items still break a rule after two feedback revisions and go to the teacher.}
\label{fig:outcomes}
\end{figure*}

\begin{table}[t]
\centering
\small
\setlength{\tabcolsep}{2.5pt}
\begin{tabular}{@{}llrrrrr@{}}
\toprule
 & Model & First & +FB & +Retry & Esc. & Audit flag \\
\midrule
Reading & Gemma 3 1B & 22.5 & 30 & 47.5 & 70 & 16.7 (2/12) \\
 & Qwen3 1.7B & 10 & 17.5 & 15 & 82.5 & 0 (0/7) \\
 & Llama 3.2 3B & 40 & 85 & 65 & 15 & 8.8 (3/34) \\
\midrule
Math & Gemma 3 1B & 57.5 & 72.5 & 67.5 & 27.5 & 30.8 (8/26) \\
 & Qwen3 1.7B & 42.5 & 60 & 45 & 40 & 5 (1/20) \\
 & Llama 3.2 3B & 40 & 82.5 & 67.5 & 17.5 & 32.1 (9/28) \\
\bottomrule
\end{tabular}
\caption{First, +FB, +Retry and Esc.\ give the percent of the 40 items in each row; +FB and +Retry include first-try passes. First: passes every check on the first try. +FB: passes within two revisions that get check feedback. +Retry: passes within two plain retries. Esc.: still fails after feedback and goes to the teacher. Audit flag: percent of the outputs accepted after feedback that the auditor flags, with counts; math counts only problems whose original the auditor solved.}
\label{tab:main}
\end{table}

\begin{table}[t]
\centering
\small
\setlength{\tabcolsep}{3pt}
\begin{tabular}{@{}lrrr@{}}
\toprule
First-try failure & Gemma 1B & Qwen 1.7B & Llama 3B \\
\midrule
\multicolumn{4}{@{}l}{\emph{Reading}} \\
\quad Sentence over 15 words & 12.5 & 80 & 10 \\
\quad Grade level above 6 & 7.5 & 27.5 & 0 \\
\quad Name missing & 27.5 & 40 & 30 \\
\quad Number missing & 2.5 & 2.5 & 2.5 \\
\quad Under 60\% of length & 60 & 30 & 40 \\
\multicolumn{4}{@{}l}{\emph{Math}} \\
\quad Sentence over 15 words & 2.5 & 55 & 7.5 \\
\quad Number missing & 37.5 & 2.5 & 10 \\
\quad Number added & 7.5 & 15 & 30 \\
\quad \quad of which the answer & 0 & 5 & 2.5 \\
\quad Question missing & 0 & 0 & 47.5 \\
\bottomrule
\end{tabular}
\caption{Percent of items whose first output fails each check (40 items per model and task; an output can fail several checks).}
\label{tab:fails}
\end{table}

\paragraph{First try.} The small models rarely met every rule on the first try (Figure~\ref{fig:outcomes}, Table~\ref{tab:main}). For reading, \firstQR\% (Qwen3 1.7B) to \firstLR\% (Llama~3.2 3B) of first outputs passed every check. For math, the range was \firstLM\% (Llama) to \firstGM\% (Gemma~3 1B).

\paragraph{Which rules fail.} The models failed on different rules (Table~\ref{tab:fails}). Qwen3 1.7B mostly wrote sentences longer than 15 words. Gemma and Llama were mostly flagged for passages under 60\% of the original length or for missing names. In math, Gemma dropped numbers, and Llama often left out the question or turned it into a statement (the check looks for a question mark). Style checks alone would have passed many of these outputs: \contentOnlyGR\% of Gemma's and \contentOnlyLR\% of Llama's first reading outputs met both style rules but failed a content rule. Number checks also caught changed facts. Gemma rewrote ``In 7 years, he will be three times as old as his nephew'' as ``In seven years, he will be four times his nephew's age''. The check reported that 3 was missing and 4 was new. The same check also raised false alarms, for example when ``a dozen'' became ``12''.

\paragraph{Revealed answers.} Some rewrites started to solve the problem. One said ``Madeline pays 60\% of \$400, which is \$240.'' A number equal to the final answer appeared in at least one attempt for \leakAnyNQM{} of Qwen's 40 problems, \leakAnyNLM{} of Llama's and \leakAnyNGM{} of Gemma's. Some of these matches are coincidences, such as a count of days that equals the answer. These numbers are not in the original problem, so the no-new-numbers check flags them.

\paragraph{Feedback versus a plain retry.} In math, more items passed with feedback than with a plain retry: \poolFbM\% versus \poolRsM\% over the three models, counting first-try passes. Feedback made \poolFbOnlyM{} items pass that retries did not, and retries made \poolRsOnlyM{} pass that feedback did not ($p=\poolClusterPM$, paired sign-flip test by problem). In reading, the rates were close (\poolFbR\% versus \poolRsR\%, $p=\poolClusterPR$) because the models split. Feedback did better for Llama (\fbOnlyLR{} versus \rsOnlyLR{} items, $p=\pMcLR$), which reached \fbLR\% with feedback and \rsLR\% with retries. Retries did better for Gemma (\rsOnlyGR{} versus \fbOnlyGR{}, $p=\pMcGR$). Gemma cut \fixNTooShortGR{} passages too short on the first try. When told to restore the content, it fixed the length in only \fixFbTooShortGR{} of them; a fresh sample fixed it in \fixRsTooShortGR{}. These per-model tests are exploratory and not corrected for multiple comparisons. The feedback arm also sees its previous draft, so this compares two ways to retry; it does not isolate the effect of the check messages. A control that resends the draft with only a note that it failed would isolate it. In code repair, a notice-only control separated being told of a failure from seeing the failed attempt \citep{ye2026failure}.

\paragraph{What is left for the teacher.} After two revisions, the checks still left \escLR\% (Llama) to \escQR\% (Qwen) of reading items and \escLM\% (Llama) to \escQM\% (Qwen) of math items for the teacher. Pooled over models, that is \poolEscR\% of reading items and \poolEscM\% of math items. These items are the least a teacher would need to look at, since accepted items can still be wrong. We did not measure how long a review takes. On average, an item needed \genFbGM{} to \genFbQR{} generations, against one for a single pass.

\paragraph{Audit of accepted outputs.} The auditor solved \solverAccK{} of the \solverAccN{} original problems correctly, so we scored math rewrites on those problems only. Among math rewrites accepted after the loop, the auditor's answer differed from the correct one for \poolAudAccKM{} of \poolAudAccNM{}: \AudAccKGM{} of \AudAccNGM{} for Gemma, \AudAccKQM{} of \AudAccNQM{} for Qwen and \AudAccKLM{} of \AudAccNLM{} for Llama. Rewrites that passed only after feedback were flagged more often (\poolAudFixedKM{} of \poolAudFixedNM{}) than rewrites that passed on the first try (\poolAudFirstKM{} of \poolAudFirstNM{}). A model can put the numbers back without keeping the problem, as in Table~\ref{tab:example}. A different answer can also come from a solver error on the new wording, since rewording alone can change a model's output \citep{zhou2026canonical}; these counts are estimates.

For reading, the auditor flagged \poolAudAccKR{} of \poolAudAccNR{} accepted rewrites. As controls, it marked \ctlIdentityK{} of \ctlIdentityN{} unchanged passages OK and flagged \ctlPlantedK{} of \ctlPlantedN{} passages with a planted false sentence. One accepted Gemma rewrite of a biology passage said ``Vertebrates are the only group of animals with a brain'' and ``Other animals don't have a brain''. The original says that vertebrates are the only chordate group that concentrates brain functions in the head.

\section{Discussion}

\paragraph{Setting the rules with teachers.} The rules in Table~\ref{tab:rules} are short enough for a teacher to read, change and test. In co-design sessions, teachers could choose the rules and thresholds for a learner and see how often a model meets them on their own materials. Two decisions seem worth testing first: which quantities and relationships in a word problem must survive a rewrite, and which flags call for a close read. Our math rules also ban hints and steps. Teachers often use such scaffolds, so the rules should let the teacher decide when to allow them.

\paragraph{A first co-design study.} A first study could work with a few teachers who support learners with SLD in low-resource schools. They would bring their own texts and problems, write or edit the rules, and review the outputs with the failed checks shown. For each output, they would mark whether it could go to a student and whether each flag was right, and the study would time each review. This would give two numbers our study lacks: how often each check is right, and how much teacher time the loop saves or costs.

\paragraph{Choosing a model.} The same loop added \gainQR{} points of passing reading items for Qwen and \gainLR{} for Llama. Whether feedback beat a plain retry also changed with the model and the task. The three models differ in size, family and training, so we cannot tell which of these drives the gap. A school that chooses an offline model can measure the escalation rate on a few dozen of its own texts before it relies on the tool.

\paragraph{What teachers still need to check.} Content checks flagged missing names and numbers that style checks would have passed, and number checks caught changed quantities. But the audit also flagged outputs that passed every check, such as the swapped goats and cows in Table~\ref{tab:example}. A view that shows the original and the rewrite side by side, with names and numbers marked, is one design to test. Whether spot checks are enough is an open question.

\paragraph{Offline use.} All three models ran offline on one laptop. We did not test low-end devices or measure speed. For llama.cpp serving one request at a time, decoding speed predicted from the model file was off by 12\% to 36\% on average on a machine left out of the fit \citep{qiu2026gguf}. A school would need to time the loop on its own device.

\section{Limitations}
This is a small pilot: 40 items per task and model, one prompt per task, one run per model with fixed seeds, three models and one laptop. The checks are rough. The Flesch--Kincaid grade counts sentence and word length, not whether a reader with dyslexia can read a text. The name check treats capitalized words that do not start a sentence as names, so it flags words such as ``War'' and misses names at the start of a sentence. The sentence splitter treats a line break as a sentence end, so a long sentence split across lines can pass. The question check only looks for a question mark, and number checks ignore units and which quantity belongs to whom (Table~\ref{tab:example}). Number matching also passes financial citations that point to the right value in the wrong role \citep{xu2026samenumber}. We did not measure how often each check is right. The auditor is another language model, from the same family as one of the tested models, so its verdicts are estimates. The texts are English benchmark items, including older literature, and may differ from classroom materials in low-resource schools. No teachers or learners took part, and we did not measure learning outcomes or review time.

\section{Conclusion}
Rules that a teacher could state in plain words can be checked automatically, and the checks show which items need a teacher. With models of 1 to 3 billion parameters, the checks still left a large share of items for the teacher, and some items that passed every check changed the meaning. Next steps are to set rules and thresholds with teachers, and to measure how often each check is right and how long reviews take. The loop also needs tests in other languages, where a single confidence threshold can pass fewer requests than in English \citep{yao2026coverage}, and on low-end devices.

\section{AI Use Statement}
ChatGPT was used to revise grammar and improve writing style.

\renewcommand{\bibfont}{\small}
\bibliography{refs,refs_arxiv}

\begin{thebibliography}{131}
\providecommand{\natexlab}[1]{#1}

\bibitem[{Abedi and Lord(2001)}]{abedi2001language}
Abedi, J.; and Lord, C. 2001.
\newblock The Language Factor in Mathematics Tests.
\newblock \emph{Applied Measurement in Education}, 14(3): 219--234.

\bibitem[{{American Psychiatric Association}(2013)}]{apa2013dsm5}
{American Psychiatric Association}. 2013.
\newblock \emph{Diagnostic and Statistical Manual of Mental Disorders}.
\newblock Arlington, VA: American Psychiatric Association, 5th edition.

\bibitem[{Atanassov et~al.(2026)Atanassov, Jiang, Ma, and Zhu}]{atanassov2026equity}
Atanassov, J.; Jiang, Z.; Ma, Y.; and Zhu, Y. 2026.
\newblock Equity Signals and Mortgage-Backed Security Returns: An AI-Agent-Assisted Systematic Meta-Analysis.
\newblock SSRN preprint 7479118.

\bibitem[{Bi et~al.(2026{\natexlab{a}})Bi, Chen, Luo, Song, Ge, Huang, Wang, Chen, Chia, Wei, Liu, Tian, Guan, Yeong, Xu, Hao, and Wang}]{bi2026thinking}
Bi, Z.; Chen, L.; Luo, H.; Song, J.; Ge, E.; Huang, J.; Wang, T.; Chen, K.; Chia, X.~L.; Wei, Z.; Liu, H.; Tian, C.; Guan, J.; Yeong, J.; Xu, Y.; Hao, J.; and Wang, P. 2026{\natexlab{a}}.
\newblock Exploring Efficiency Frontiers of Thinking Budget in Medical Reasoning: Scaling Laws between Computational Resources and Reasoning Quality.
\newblock \emph{Journal of Biomedical Informatics}, 178: 105025.

\bibitem[{Bi et~al.(2026{\natexlab{b}})Bi, Hao, Ma, Zhang, Liu, and Chia}]{bi2026harness}
Bi, Z.; Hao, J.; Ma, Y.; Zhang, X.; Liu, J.; and Chia, X.~L. 2026{\natexlab{b}}.
\newblock Benchmark, Agent, and Tool-Use Harnesses for Large Language Models: A Taxonomy of Evaluation Infrastructure.
\newblock \emph{SSRN preprint}.

\bibitem[{Bi et~al.(2026{\natexlab{c}})Bi, Li, Ge, Song, Lei, and Huang}]{bi2026agentic}
Bi, Z.; Li, X.; Ge, E.; Song, J.; Lei, Y.; and Huang, B. 2026{\natexlab{c}}.
\newblock Agentic {AI} and Autonomous Agents Development Strategies.
\newblock TechRxiv preprint, \url{https://doi.org/10.36227/techrxiv.176800191.10311184/v1}.

\bibitem[{{British Dyslexia Association}(2023)}]{bda2023style}
{British Dyslexia Association}. 2023.
\newblock Dyslexia Style Guide.
\newblock British Dyslexia Association.
\newblock Accessed 2026-12-03.

\bibitem[{Cai et~al.(2025)Cai, Qiu, Ma, Zhao, Zhou, Liao, Yu, Huang, Wan, Lin, Kordjamshidi, Zhang, Xiao, Gu, Peng, and Hu}]{cai2025mmgr}
Cai, Z.; Qiu, H.; Ma, T.; Zhao, H.; Zhou, G.; Liao, T.; Yu, X.~V.; Huang, K.-H.; Wan, K.; Lin, S.; Kordjamshidi, P.; Zhang, M.; Xiao, W.; Gu, J.; Peng, N.; and Hu, J. 2025.
\newblock {MMGR}: Multi-Modal Generative Reasoning Benchmark and Evaluation.
\newblock arXiv:2512.14691.

\bibitem[{Chan et~al.(2023)Chan, Salganik, Markelius, Pang, Rajkumar, Krasheninnikov, Langosco, He, Duan, Carroll, Lin, Mayhew, Collins, Molamohammadi, Burden, Zhao, Rismani, Voudouris, Bhatt, Weller, Krueger, and Maharaj}]{chan2023agentic}
Chan, A.; Salganik, R.; Markelius, A.; Pang, C.; Rajkumar, N.; Krasheninnikov, D.; Langosco, L.; He, Z.; Duan, Y.; Carroll, M.; Lin, M.; Mayhew, A.; Collins, K.; Molamohammadi, M.; Burden, J.; Zhao, W.; Rismani, S.; Voudouris, K.; Bhatt, U.; Weller, A.; Krueger, D.; and Maharaj, T. 2023.
\newblock Harms from Increasingly Agentic Algorithmic Systems.
\newblock In \emph{Proceedings of the 2023 ACM Conference on Fairness, Accountability, and Transparency (FAccT '23)}, 651--666. Chicago, IL, USA: ACM.

\bibitem[{Chang et~al.(2026)Chang, Wang, Liu, Chen, and Fan}]{chang2026uncertainty}
Chang, M.; Wang, Y.; Liu, Y.; Chen, H.; and Fan, C. 2026.
\newblock Uncertainty-Aware Credit-Risk Prediction with Structured {Bayesian} Temporal Modeling.
\newblock In \emph{2026 5th International Conference on Cloud Computing, Big Data Application and Software Engineering (CBASE)}, 388--393. IEEE.

\bibitem[{Chen et~al.(2026{\natexlab{a}})Chen, Liu, Ao, Do, and Qiu}]{chen2026gpagent}
Chen, B.; Liu, X.; Ao, Y.; Do, H.; and Qiu, J. 2026{\natexlab{a}}.
\newblock {GPA}gent{B}ench-2{K}: Benchmarking Large Language Model Agents in Complex Clinical Action Space.
\newblock In \emph{Proceedings of the 2026 Conference on Empirical Methods in Natural Language Processing}, 14824--14853. Association for Computational Linguistics.

\bibitem[{Chen et~al.(2026{\natexlab{b}})Chen, Dai, Chen, Min, Li, Su, Dou, and Wang}]{chen2026evocanvas}
Chen, K.; Dai, C.; Chen, H.; Min, D.; Li, H.; Su, X.; Dou, Z.; and Wang, J. 2026{\natexlab{b}}.
\newblock Render, Retrieve, Refine: Test-Time Evolution for Structured Visual Generation.
\newblock arXiv:2612.23069.

\bibitem[{Chen et~al.(2025)Chen, Lin, Xu, Shen, Yao, Rimchala, Zhang, and Huang}]{chen2025r2i}
Chen, K.; Lin, Z.; Xu, Z.; Shen, Y.; Yao, Y.; Rimchala, J.; Zhang, J.; and Huang, L. 2025.
\newblock {R}2{I}-Bench: Benchmarking Reasoning-Driven Text-to-Image Generation.
\newblock In \emph{Proceedings of the 2025 Conference on Empirical Methods in Natural Language Processing}, 12595--12630. Association for Computational Linguistics.

\bibitem[{Chen et~al.(2022)Chen, Zhao, Fang, Fetahu, Rokhlenko, and Malmasi}]{chen2022rewriting}
Chen, Z.; Zhao, J.; Fang, A.; Fetahu, B.; Rokhlenko, O.; and Malmasi, S. 2022.
\newblock Reinforced Question Rewriting for Conversational Question Answering.
\newblock In \emph{Proceedings of the 2022 Conference on Empirical Methods in Natural Language Processing: Industry Track}, 357--370. Association for Computational Linguistics.

\bibitem[{Cheng et~al.(2027)Cheng, Lai, Liu, and Sun}]{cheng2027ondevice}
Cheng, Z.; Lai, L.; Liu, Y.; and Sun, Y. 2027.
\newblock Toward sustainable on-device intelligence: A survey on energy-efficient {RAG} systems with small language models.
\newblock \emph{Neurocomputing}, 710: 135448.

\bibitem[{Cobbe et~al.(2021)Cobbe, Kosaraju, Bavarian, Chen, Jun, Kaiser, Plappert, Tworek, Hilton, Nakano, Hesse, and Schulman}]{cobbe2021gsm8k}
Cobbe, K.; Kosaraju, V.; Bavarian, M.; Chen, M.; Jun, H.; Kaiser, L.; Plappert, M.; Tworek, J.; Hilton, J.; Nakano, R.; Hesse, C.; and Schulman, J. 2021.
\newblock Training Verifiers to Solve Math Word Problems.
\newblock arXiv:2110.14168.

\bibitem[{Crossley et~al.(2023)Crossley, Heintz, Choi, Batchelor, Karimi, and Malatinszky}]{crossley2023clear}
Crossley, S.~A.; Heintz, A.; Choi, J.~S.; Batchelor, J.; Karimi, M.; and Malatinszky, A. 2023.
\newblock A large-scaled corpus for assessing text readability.
\newblock \emph{Behavior Research Methods}, 55(2): 491--507.
\newblock Published online 2022.

\bibitem[{Dabaghi, D'Urso, and Sciarrone(2026)}]{dabaghi2026dyslexia}
Dabaghi, K.; D'Urso, S.; and Sciarrone, F. 2026.
\newblock Artificial intelligence to help people with dyslexia in education: An interdisciplinary literature review.
\newblock \emph{International Journal of Artificial Intelligence in Education}, 36(1-2): 100012.

\bibitem[{Devaraj et~al.(2022)Devaraj, Sheffield, Wallace, and Li}]{devaraj2022factuality}
Devaraj, A.; Sheffield, W.; Wallace, B.; and Li, J.~J. 2022.
\newblock Evaluating Factuality in Text Simplification.
\newblock In \emph{Proceedings of the 60th Annual Meeting of the Association for Computational Linguistics (Volume 1: Long Papers)}, 7331--7345. Dublin, Ireland: Association for Computational Linguistics.

\bibitem[{Ding et~al.(2026)Ding, Han, Yang, Wang, Bi, Song, Hao, Song, Ge, Peng, Liu, Liang, Zhang, Liu, Xu, Huang, Mo, Yu, Qiao, Zhang, and Ma}]{ding2026crosslingual}
Ding, Y.; Han, X.; Yang, J.; Wang, T.; Bi, Z.; Song, X.; Hao, J.; Song, J.; Ge, E.; Peng, B.; Liu, Z.; Liang, C.~X.; Zhang, Y.; Liu, M.; Xu, J.; Huang, B.; Mo, Y.; Yu, Z.; Qiao, J.; Zhang, D.; and Ma, Y. 2026.
\newblock Cross-Lingual Transfer Learning in Large Language Models: Multilingual Representations and Low-Resource Adaptation.
\newblock TechRxiv preprint, \url{https://doi.org/10.36227/techrxiv.176799777.79169627/v1}.

\bibitem[{Farajidizaji, Raina, and Gales(2024)}]{farajidizaji2024readability}
Farajidizaji, A.; Raina, V.; and Gales, M. 2024.
\newblock Is It Possible to Modify Text to a Target Readability Level? An Initial Investigation Using Zero-Shot Large Language Models.
\newblock In \emph{Proceedings of the 2024 Joint International Conference on Computational Linguistics, Language Resources and Evaluation (LREC-COLING 2024)}, 9325--9339. Torino, Italia: ELRA and ICCL.

\bibitem[{Faustini et~al.(2023)Faustini, Chen, Fetahu, Rokhlenko, and Malmasi}]{faustini2023surf}
Faustini, P.; Chen, Z.; Fetahu, B.; Rokhlenko, O.; and Malmasi, S. 2023.
\newblock Answering Unanswered Questions through Semantic Reformulations in Spoken {QA}.
\newblock In \emph{Proceedings of the 61st Annual Meeting of the Association for Computational Linguistics (Volume 5: Industry Track)}, 729--743. Association for Computational Linguistics.

\bibitem[{Fetahu et~al.(2023{\natexlab{a}})Fetahu, Chen, Kar, Rokhlenko, and Malmasi}]{fetahu2023multiconer}
Fetahu, B.; Chen, Z.; Kar, S.; Rokhlenko, O.; and Malmasi, S. 2023{\natexlab{a}}.
\newblock {M}ulti{C}o{NER} v2: a Large Multilingual dataset for Fine-grained and Noisy Named Entity Recognition.
\newblock In \emph{Findings of the Association for Computational Linguistics: EMNLP 2023}, 2027--2051. Association for Computational Linguistics.

\bibitem[{Fetahu et~al.(2023{\natexlab{b}})Fetahu, Chen, Rokhlenko, and Malmasi}]{fetahu2023instructpts}
Fetahu, B.; Chen, Z.; Rokhlenko, O.; and Malmasi, S. 2023{\natexlab{b}}.
\newblock {I}nstruct{PTS}: Instruction-Tuning {LLM}s for Product Title Summarization.
\newblock In \emph{Proceedings of the 2023 Conference on Empirical Methods in Natural Language Processing: Industry Track}, 663--674. Association for Computational Linguistics.

\bibitem[{Fetahu et~al.(2023{\natexlab{c}})Fetahu, Kar, Chen, Rokhlenko, and Malmasi}]{fetahu2023semeval}
Fetahu, B.; Kar, S.; Chen, Z.; Rokhlenko, O.; and Malmasi, S. 2023{\natexlab{c}}.
\newblock {S}em{E}val-2023 Task 2: Fine-grained Multilingual Named Entity Recognition ({M}ulti{C}o{NER} 2).
\newblock In \emph{Proceedings of the 17th International Workshop on Semantic Evaluation (SemEval-2023)}, 2247--2265. Association for Computational Linguistics.

\bibitem[{Geifman and El-Yaniv(2017)}]{geifman2017selective}
Geifman, Y.; and El-Yaniv, R. 2017.
\newblock Selective Classification for Deep Neural Networks.
\newblock In \emph{Advances in Neural Information Processing Systems}, volume~30.

\bibitem[{{Gemma Team}(2025)}]{gemma2025}
{Gemma Team}. 2025.
\newblock Gemma 3 Technical Report.
\newblock arXiv:2503.19786.

\bibitem[{Gou et~al.(2024)Gou, Shao, Gong, Shen, Yang, Duan, and Chen}]{gou2024critic}
Gou, Z.; Shao, Z.; Gong, Y.; Shen, Y.; Yang, Y.; Duan, N.; and Chen, W. 2024.
\newblock {CRITIC}: Large Language Models Can Self-Correct with Tool-Interactive Critiquing.
\newblock In \emph{The Twelfth International Conference on Learning Representations (ICLR)}.
\newblock ArXiv:2305.11738.

\bibitem[{Grattafiori et~al.(2024)}]{llama3_2024}
Grattafiori, A.; et~al. 2024.
\newblock The Llama 3 Herd of Models.
\newblock arXiv:2407.21783.

\bibitem[{Guo et~al.(2025)Guo, Qi, Zhao, Xu, and Xu}]{guo2025lightllm}
Guo, J.; Qi, Z.; Zhao, X.; Xu, S.; and Xu, H. 2025.
\newblock {LightLLM-Enhanced} Multi-Robot Collaboration with Human-in-the-Loop.
\newblock In \emph{2025 8th International Conference on Robotics, Control and Automation Engineering (RCAE)}, 27--32. IEEE.

\bibitem[{Guo et~al.(2026)Guo, Chen, Zhang, Wang, and Tang}]{guo2026routing}
Guo, Y.; Chen, X.; Zhang, S.; Wang, X.; and Tang, H. 2026.
\newblock When Safety Routing Breaks: Understanding Alignment Fragility under Benign Fine-Tuning.
\newblock In \emph{Findings of the Association for Computational Linguistics: EMNLP 2026}, 12748--12762. Association for Computational Linguistics.

\bibitem[{Han et~al.(2026)Han, Cui, Guo, Wang, and Lyu}]{han2026read}
Han, F.; Cui, H.; Guo, L.; Wang, Z.; and Lyu, Z. 2026.
\newblock Read Before You Think: Mitigating {LLM} Comprehension Failures with Step-by-Step Reading.
\newblock In \emph{2026 IEEE International Conference on Acoustics, Speech and Signal Processing (ICASSP)}, 17107--17111. IEEE.

\bibitem[{He et~al.(2026)He, Shang, Xu, Huang, Lyu, Li, and Tang}]{he2026semantic}
He, J.; Shang, D.; Xu, Y.; Huang, S.; Lyu, Y.; Li, J.; and Tang, S. 2026.
\newblock Semantic Signal-Assisted Inspection and Recovery Allocation in Reverse Logistics.
\newblock In \emph{2026 IEEE 4th International Conference on Artificial Intelligence, Blockchain, and Internet of Things (AIBThings)}, 1--7. IEEE.

\bibitem[{Holstein and Aleven(2022)}]{holstein2022complementarity}
Holstein, K.; and Aleven, V. 2022.
\newblock Designing for human--{AI} complementarity in {K}-12 education.
\newblock \emph{AI Magazine}, 43(2): 239--248.

\bibitem[{Holstein, McLaren, and Aleven(2019)}]{holstein2019codesign}
Holstein, K.; McLaren, B.~M.; and Aleven, V. 2019.
\newblock Co-Designing a Real-Time Classroom Orchestration Tool to Support Teacher--{AI} Complementarity.
\newblock \emph{Journal of Learning Analytics}, 6(2).

\bibitem[{Hong et~al.(2025)Hong, Rao, Wang, Chen, and Najafizadeh}]{hong2025chatbci4als}
Hong, J.; Rao, P.; Wang, W.; Chen, S.; and Najafizadeh, L. 2025.
\newblock {ChatBCI-4-ALS}: A High-Performance, LLM-Driven, Intent-Based {BCI} Communication System for Individuals with {ALS}.
\newblock In \emph{2025 47th Annual International Conference of the IEEE Engineering in Medicine and Biology Society (EMBC)}, 1--6. IEEE.

\bibitem[{Hong et~al.(2026)Hong, Rao, Wang, and Najafizadeh}]{hong2026chatbciassist}
Hong, J.; Rao, P.; Wang, W.; and Najafizadeh, L. 2026.
\newblock {ChatBCI-Assist}: An Intent-Based {P300} Speller with a Locally Deployed {LLM} and Adaptive Stopping Strategy Enabling Record Online Spelling Performance.
\newblock \emph{IEEE Transactions on Biomedical Engineering}, 73(8): 2876--2888.

\bibitem[{Hong, Wang, and Najafizadeh(2026)}]{hong2026chatbci}
Hong, J.; Wang, W.; and Najafizadeh, L. 2026.
\newblock {ChatBCI}, a {P300} speller {BCI} with context-driven word prediction leveraging large language models, from concept to evaluation.
\newblock \emph{Scientific Reports}, 16(1): 6379.

\bibitem[{Huang et~al.(2024)Huang, Chen, Mishra, Zheng, Yu, Song, and Zhou}]{huang2024selfcorrect}
Huang, J.; Chen, X.; Mishra, S.; Zheng, H.~S.; Yu, A.~W.; Song, X.; and Zhou, D. 2024.
\newblock Large Language Models Cannot Self-Correct Reasoning Yet.
\newblock In \emph{The Twelfth International Conference on Learning Representations (ICLR)}.
\newblock ArXiv:2310.01798.

\bibitem[{Huang et~al.(2026{\natexlab{a}})Huang, He, Shang, Xu, Li, Lyu, and Nair}]{huang2026dacri}
Huang, S.; He, J.; Shang, D.; Xu, Y.; Li, J.; Lyu, Y.; and Nair, L.~M. 2026{\natexlab{a}}.
\newblock {DACRI}: Decision-Aware Causal Intervention Ranking for Critical Supply Chains.
\newblock arXiv:2608.11154.

\bibitem[{Huang, Xu, and Jiang(2026)}]{huang2026card}
Huang, W.; Xu, S.; and Jiang, Z. 2026.
\newblock Privacy-Aware Distributed {RAG} with Confidence-Aware Retrieval Routing.
\newblock In \emph{2026 3rd International Conference on Image Processing and Artificial Intelligence (ICIPAI)}, 327--332. IEEE.

\bibitem[{Huang et~al.(2027)Huang, Li, Zhu, Zhang, Liu, and Lei}]{huang2027lara}
Huang, Y.; Li, A.; Zhu, H.; Zhang, M.; Liu, Y.; and Lei, H. 2027.
\newblock {LARA-MAPE}: Layer-Wise Asymmetric Rank Allocation and Multi-Turn Post-Editing for Low-Resource Neural Machine Translation.
\newblock \emph{Computers, Materials \& Continua}, 90(2): 75.

\bibitem[{Huang et~al.(2026{\natexlab{b}})Huang, Li, Li, Wang, Chen, Ge, Si, Shen, Yang, Wang, and Guo}]{huang2026gui}
Huang, Y.; Li, B.; Li, N.; Wang, Z.; Chen, K.; Ge, H.; Si, Q.; Shen, Y.; Yang, R.; Wang, G.; and Guo, H. 2026{\natexlab{b}}.
\newblock {GUI} Agents for Continual Game Generation.
\newblock In \emph{Findings of the Association for Computational Linguistics: EMNLP 2026}, 23260--23278. Association for Computational Linguistics.

\bibitem[{Huang et~al.(2026{\natexlab{c}})Huang, Zhang, Lei, Ji, Wang, and Zhu}]{huang2026ceagent}
Huang, Y.; Zhang, M.; Lei, H.; Ji, C.; Wang, J.; and Zhu, H. 2026{\natexlab{c}}.
\newblock CE-Agent: A Cloud-Edge Collaborative Agent Framework with Dynamic Offloading and Synergistic Distillation.
\newblock \emph{Journal of Cloud Computing}, 15(1): 154.

\bibitem[{Huang et~al.(2025)Huang, Luo, Wen, Wang, Bi, Song, Liu, Song, Hao, and Liang}]{huang2025finetuning}
Huang, Z.; Luo, H.; Wen, Y.; Wang, T.; Bi, Z.; Song, J.; Liu, M.; Song, X.; Hao, J.; and Liang, C.~X. 2025.
\newblock Methodologies and Advances in Fine-Tuning Techniques for Large Language Models.
\newblock TechRxiv preprint, \url{https://doi.org/10.36227/techrxiv.174682673.38816623/v1}.

\bibitem[{Jia et~al.(2026)Jia, Geng, Yang, and Zhang}]{jia2026finger}
Jia, Y.; Geng, H.; Yang, W.; and Zhang, M. 2026.
\newblock Give the Model a Finger: Developmentally Aligned Evaluation of Counting in Vision-Language Models.
\newblock arXiv:2610.27756.

\bibitem[{Jiang et~al.(2026)Jiang, Zhang, Huang, Pi, Shawulieti, and Xu}]{jiang2026apirouter}
Jiang, Z.; Zhang, S.; Huang, W.; Pi, S.; Shawulieti, S.; and Xu, S. 2026.
\newblock Semantic-Aware Intelligent Request Routing in Multi-Model {LLM} Backend Gateways.
\newblock In \emph{2026 9th International Conference on Computer Information Science and Application Technology (CISAT)}, 1138--1143. IEEE.

\bibitem[{Kew et~al.(2023)Kew, Chi, V{\'a}squez-Rodr{\'i}guez, Agrawal, Aumiller, Alva-Manchego, and Shardlow}]{kew2023bless}
Kew, T.; Chi, A.; V{\'a}squez-Rodr{\'i}guez, L.; Agrawal, S.; Aumiller, D.; Alva-Manchego, F.; and Shardlow, M. 2023.
\newblock {BLESS}: Benchmarking Large Language Models on Sentence Simplification.
\newblock In \emph{Proceedings of the 2023 Conference on Empirical Methods in Natural Language Processing}, 13291--13309. Singapore: Association for Computational Linguistics.

\bibitem[{Kincaid et~al.(1975)Kincaid, Fishburne, Rogers, and Chissom}]{kincaid1975derivation}
Kincaid, J.~P.; Fishburne, R.~P., Jr.; Rogers, R.~L.; and Chissom, B.~S. 1975.
\newblock Derivation of New Readability Formulas (Automated Readability Index, Fog Count and Flesch Reading Ease Formula) for Navy Enlisted Personnel.
\newblock Technical Report Research Branch Report 8-75, Chief of Naval Technical Training, Naval Air Station Memphis, Millington, TN.

\bibitem[{Kong et~al.(2025)Kong, Li, Zeng, Xin, Messica, Lin, Zhao, Kellis, Tang, and Zitnik}]{kong2025token}
Kong, Z.; Li, Y.; Zeng, F.; Xin, L.; Messica, S.; Lin, X.; Zhao, P.; Kellis, M.; Tang, H.; and Zitnik, M. 2025.
\newblock Token Reduction Should Go Beyond Efficiency in Generative Models -- From Vision, Language to Multimodality.
\newblock \emph{arXiv preprint arXiv:2505.18227}.

\bibitem[{Ledoyen et~al.(2025)Ledoyen, Dias, Pantin, Lechervy, Maurel, and Chahir}]{ledoyen2025etr}
Ledoyen, F.; Dias, G.; Pantin, J.; Lechervy, A.; Maurel, F.; and Chahir, Y. 2025.
\newblock Facilitating Cognitive Accessibility with {LLM}s: A Multi-Task Approach to Easy-to-Read Text Generation.
\newblock In \emph{Proceedings of the 2025 Conference on Empirical Methods in Natural Language Processing}, 11771--11797. Suzhou, China: Association for Computational Linguistics.

\bibitem[{Lei et~al.(2025)Lei, Xu, Liang, Bi, Li, Zhang, Song, and Yu}]{lei2025agents}
Lei, Y.; Xu, J.; Liang, C.~X.; Bi, Z.; Li, X.; Zhang, D.; Song, J.; and Yu, Z. 2025.
\newblock Large Language Model Agents: A Comprehensive Survey on Architectures, Capabilities, and Applications.
\newblock Preprints.org, \url{https://doi.org/10.20944/preprints202512.2119.v1}.

\bibitem[{Li et~al.(2026)Li, Yang, Yin, Thogarrati, Chang, Singer, Lin, Huang, and Zhang}]{li2026mrmad}
Li, Y.; Yang, N.; Yin, S.; Thogarrati, S.; Chang, S.-E.; Singer, A.~C.; Lin, X.; Huang, C.-C.; and Zhang, S. 2026.
\newblock {MRMAD}: A Multi-Round Multi-Audio Benchmark for Evaluating Acoustic Degradation Perception in Large Audio-Language Models.
\newblock In \emph{Findings of the Association for Computational Linguistics: EMNLP 2026}, 47028--47054. Association for Computational Linguistics.

\bibitem[{Liang et~al.(2025)Liang, Bi, Wang, Liu, Song, Zhang, Song, Niu, Peng, Chen, Liu, Hao, and Ho}]{liang2025lora}
Liang, C.~X.; Bi, Z.; Wang, T.; Liu, M.; Song, X.; Zhang, Y.; Song, J.; Niu, Q.; Peng, B.; Chen, K.; Liu, J.; Hao, J.; and Ho, I. 2025.
\newblock Low-Rank Adaptation for Scalable Large Language Models: A Comprehensive Survey.
\newblock TechRxiv preprint, \url{https://doi.org/10.36227/techrxiv.174613328.82961968/v1}.

\bibitem[{Liu(2026{\natexlab{a}})}]{liu2026beyond}
Liu, J. 2026{\natexlab{a}}.
\newblock Beyond Break-Even: Validation-Aware Reuse of {LLM}-Generated Query Programs.
\newblock Preprint, \url{https://j45856021-dev.github.io/papers/beyond-break-even-query-programs.html}.

\bibitem[{Liu(2026{\natexlab{b}})}]{liu2026aps}
Liu, J. 2026{\natexlab{b}}.
\newblock Communication-Efficient Distributed Training Framework for Large Language Models Based on Adaptive Parameter Synchronization.
\newblock In \emph{2026 6th International Conference on Intelligent Communications and Computing (ICICC)}, 296--299. IEEE.

\bibitem[{Liu(2026{\natexlab{c}})}]{liu2026skills}
Liu, J. 2026{\natexlab{c}}.
\newblock How Many Agent Skills Fit? Measuring Skill-Listing Overflow in {GitHub} Repositories.
\newblock Preprint, \url{https://j45856021-dev.github.io/papers/how-many-agent-skills-fit.html}.

\bibitem[{Liu(2026{\natexlab{d}})}]{liu2026picking}
Liu, J. 2026{\natexlab{d}}.
\newblock Picking Among Sampled Action Chunks Without a Verifier Did Not Detectably Beat Greedy Decoding: Three Pre-Registered Tests on a Parallel-Decoding {VLA}.
\newblock Draft, not peer reviewed, \url{https://j45856021-dev.github.io/papers/sampled-action-chunks-greedy-decoding.html}.

\bibitem[{Liu(2026{\natexlab{e}})}]{liu2026kubernetes}
Liu, J. 2026{\natexlab{e}}.
\newblock Small Open {LLMs} Still Write Removed {Kubernetes} {API} Versions.
\newblock Draft, not peer reviewed, \url{https://j45856021-dev.github.io/papers/small-llms-removed-kubernetes-apis.html}.

\bibitem[{Liu(2026{\natexlab{f}})}]{liu2026checker}
Liu, J. 2026{\natexlab{f}}.
\newblock When the Model Behind a Check Changes: How Updates, Quantization and Serving Move Single Verdicts.
\newblock Draft, not peer reviewed, \url{https://j45856021-dev.github.io/papers/model-behind-check-changes.html}.

\bibitem[{Liu(2027)}]{liu2027party}
Liu, J. 2027.
\newblock Does a Party Label Change a Fact-Checker's Verdict When the Evidence Is on the Page?
\newblock In \emph{AAAI-27 Bridge Program on Bridging AI and Democracy (BRAID)}. Montr{\'e}al, Canada.
\newblock Non-archival, \url{https://j45856021-dev.github.io/papers/party-label-verdicts.html}.

\bibitem[{Liu and Huang(2026)}]{liu2026decision}
Liu, J.; and Huang, W. 2026.
\newblock Decision Benchmarks Rank Routing Engines but Do Not Certify Routing Gains.
\newblock Preprint, \url{https://j45856021-dev.github.io/papers/decision-benchmarks-routing.html}.

\bibitem[{Liu, Huang, and Liu(2026)}]{liu2026breakeven}
Liu, J.; Huang, W.; and Liu, J. 2026.
\newblock Break-Even Rules for Agent Context Management under Prompt Caching.
\newblock Preprint, \url{https://j45856021-dev.github.io/papers/break-even-agent-context-caching.html}.

\bibitem[{Liu et~al.(2026{\natexlab{a}})Liu, Sun, Liu, Huang, Fang, Zhu, and Zhang}]{liu2026copies}
Liu, J.; Sun, Y.; Liu, J.; Huang, W.; Fang, W.; Zhu, J.; and Zhang, M. 2026{\natexlab{a}}.
\newblock Per-Agent Copies of Agent Skills in Open-Source Repositories.
\newblock Preprint, \url{https://j45856021-dev.github.io/papers/per-agent-skill-copies.html}.

\bibitem[{Liu et~al.(2025{\natexlab{a}})Liu, Li, Li, Qu, Wang, Peng, Song, Liu, Jiang, and Li}]{liu2025lasso}
Liu, X.; Li, M.; Li, X.; Qu, L.; Wang, G.; Peng, Z.; Song, Y.; Liu, Z.; Jiang, L.; and Li, J. 2025{\natexlab{a}}.
\newblock Enhanced Structured Lasso Pruning with Class-wise Information.
\newblock arXiv:2502.09125.

\bibitem[{Liu et~al.(2024{\natexlab{a}})Liu, Liu, Ye, Shen, Li, Jiang, and Li}]{liu2024fedlpa}
Liu, X.; Liu, L.; Ye, F.; Shen, Y.; Li, X.; Jiang, L.; and Li, J. 2024{\natexlab{a}}.
\newblock {FedLPA}: One-shot Federated Learning with Layer-Wise Posterior Aggregation.
\newblock In \emph{Advances in Neural Information Processing Systems}, volume~37, 81510--81548.

\bibitem[{Liu et~al.(2025{\natexlab{b}})Liu, Tang, Li, Song, Ji, Liu, Han, Jiang, and Li}]{liu2025ofl}
Liu, X.; Tang, Z.; Li, X.; Song, Y.; Ji, S.; Liu, Z.; Han, B.; Jiang, L.; and Li, J. 2025{\natexlab{b}}.
\newblock One-shot Federated Learning Methods: A Practical Guide.
\newblock In \emph{Proceedings of the Thirty-Fourth International Joint Conference on Artificial Intelligence}, 10573--10581.

\bibitem[{Liu et~al.(2025{\natexlab{c}})Liu, Min, Wang, Yao, Han, Zhang, He, Li, Qi, Xu, Ding, Tang, You, Ai, Yang, He, and Shi}]{liu2025sedm}
Liu, Y.; Min, A.; Wang, Y.; Yao, Y.; Han, Y.; Zhang, R.; He, J.; Li, Z.; Qi, Y.; Xu, H.; Ding, Z.; Tang, Y.; You, Q.; Ai, L.; Yang, E.; He, L.; and Shi, T. 2025{\natexlab{c}}.
\newblock SEDM: Selective Self-Evolving Distributed Memory for Agents.
\newblock \emph{arXiv preprint arXiv:2509.09498}.

\bibitem[{Liu et~al.(2026{\natexlab{b}})Liu, Peng, Shen, and Gao}]{liu2026causal}
Liu, Z.; Peng, N.; Shen, M.; and Gao, Z. 2026{\natexlab{b}}.
\newblock Causal Discovery Bench: Can {LLMs} Autonomously Conduct Effective Experiments?
\newblock \emph{arXiv preprint arXiv:2611.09934}.

\bibitem[{Liu et~al.(2024{\natexlab{b}})Liu, Zhao, Iandola, Lai, Tian, Fedorov, Xiong, Chang, Shi, Krishnamoorthi, Lai, and Chandra}]{liu2024mobilellm}
Liu, Z.; Zhao, C.; Iandola, F.; Lai, C.; Tian, Y.; Fedorov, I.; Xiong, Y.; Chang, E.; Shi, Y.; Krishnamoorthi, R.; Lai, L.; and Chandra, V. 2024{\natexlab{b}}.
\newblock {MobileLLM}: Optimizing Sub-billion Parameter Language Models for On-Device Use Cases.
\newblock In \emph{Proceedings of the 41st International Conference on Machine Learning}, volume 235 of \emph{Proceedings of Machine Learning Research}, 32431--32454. PMLR.

\bibitem[{Madaan et~al.(2023)Madaan, Tandon, Gupta, Hallinan, Gao, Wiegreffe, Alon, Dziri, Prabhumoye, Yang, Gupta, Majumder, Hermann, Welleck, Yazdanbakhsh, and Clark}]{madaan2023selfrefine}
Madaan, A.; Tandon, N.; Gupta, P.; Hallinan, S.; Gao, L.; Wiegreffe, S.; Alon, U.; Dziri, N.; Prabhumoye, S.; Yang, Y.; Gupta, S.; Majumder, B.~P.; Hermann, K.; Welleck, S.; Yazdanbakhsh, A.; and Clark, P. 2023.
\newblock Self-Refine: Iterative Refinement with Self-Feedback.
\newblock In \emph{Advances in Neural Information Processing Systems}, volume~36.
\newblock ArXiv:2303.17651.

\bibitem[{Malik et~al.(2024)Malik, Mayhew, Piech, and Bicknell}]{malik2024tarzan}
Malik, A.; Mayhew, S.; Piech, C.; and Bicknell, K. 2024.
\newblock From Tarzan to {T}olkien: Controlling the Language Proficiency Level of {LLM}s for Content Generation.
\newblock In \emph{Findings of the Association for Computational Linguistics: ACL 2024}, 15670--15693. Bangkok, Thailand: Association for Computational Linguistics.

\bibitem[{{Meta}(2024)}]{meta2024llama32}
{Meta}. 2024.
\newblock Llama 3.2 Model Card.
\newblock GitHub repository meta-llama/llama-models.
\newblock Accessed 2026-12-16.

\bibitem[{Miao and Holmes(2023)}]{unesco2023genai}
Miao, F.; and Holmes, W. 2023.
\newblock Guidance for generative {AI} in education and research.
\newblock Technical report, UNESCO, Paris.

\bibitem[{Mo and Hu(2024)}]{mo2024expertease}
Mo, K.; and Hu, R. 2024.
\newblock {E}xpert{E}ase: A Multi-Agent Framework for Grade-Specific Document Simplification with Large Language Models.
\newblock In \emph{Findings of the Association for Computational Linguistics: EMNLP 2024}, 9080--9099. Miami, Florida, USA: Association for Computational Linguistics.

\bibitem[{Mozannar and Sontag(2020)}]{mozannar2020defer}
Mozannar, H.; and Sontag, D. 2020.
\newblock Consistent Estimators for Learning to Defer to an Expert.
\newblock In \emph{Proceedings of the 37th International Conference on Machine Learning}, volume 119 of \emph{Proceedings of Machine Learning Research}. PMLR.

\bibitem[{Nair et~al.(2026)Nair, Huang, Lo, Xu, and Shang}]{nair2026reward}
Nair, L.~M.; Huang, S.; Lo, F.; Xu, Y.; and Shang, D. 2026.
\newblock Reward Blindness: A Theoretical Framework for Diagnosing Reinforcement Learning Reward Limitations in {Text-to-SQL}.
\newblock arXiv:2611.29930.

\bibitem[{{Ollama contributors}(2026)}]{ollama}
{Ollama contributors}. 2026.
\newblock Ollama.
\newblock GitHub repository.
\newblock MIT license. Accessed 2026-12-03.

\bibitem[{Patwa et~al.(2024)Patwa, Filice, Chen, Castellucci, Rokhlenko, and Malmasi}]{patwa2024peft}
Patwa, P.; Filice, S.; Chen, Z.; Castellucci, G.; Rokhlenko, O.; and Malmasi, S. 2024.
\newblock Enhancing Low-Resource {LLM}s Classification with {PEFT} and Synthetic Data.
\newblock In \emph{Proceedings of the 2024 Joint International Conference on Computational Linguistics, Language Resources and Evaluation (LREC-COLING 2024)}, 6017--6023. ELRA and ICCL.

\bibitem[{Qiu et~al.(2026)Qiu, Xu, Su, Chen, Xu, and Dai}]{qiu2026gguf}
Qiu, X.; Xu, C.; Su, B.; Chen, Z.; Xu, R.; and Dai, S. 2026.
\newblock {GGUF}-Metadata Prediction of Single-Sequence {llama.cpp} Throughput Across Three Systems.
\newblock arXiv:2609.14864.

\bibitem[{Qu et~al.(2025)Qu, Li, Wang, Liu, Li, Nie, and Chua}]{qu2025silmm}
Qu, L.; Li, H.; Wang, W.; Liu, X.; Li, J.; Nie, L.; and Chua, T.-S. 2025.
\newblock {SILMM}: Self-Improving Large Multimodal Models for Compositional Text-to-Image Generation.
\newblock In \emph{2025 IEEE/CVF Conference on Computer Vision and Pattern Recognition (CVPR)}, 18497--18508. IEEE.

\bibitem[{Rello et~al.(2013)Rello, Baeza-Yates, Dempere-Marco, and Saggion}]{rello2013dyslexia}
Rello, L.; Baeza-Yates, R.; Dempere-Marco, L.; and Saggion, H. 2013.
\newblock Frequent Words Improve Readability and Short Words Improve Understandability for People with Dyslexia.
\newblock In \emph{Human-Computer Interaction -- INTERACT 2013}, volume 8120 of \emph{Lecture Notes in Computer Science}, 203--219. Berlin, Heidelberg: Springer.

\bibitem[{Ren et~al.(2026)Ren, Li, Liu, Liu, and Schwing}]{ren2026hcdlm}
Ren, H.; Li, Z.; Liu, C.; Liu, H.; and Schwing, A. 2026.
\newblock Hierarchical Continuous Diffusion Language Models.
\newblock arXiv:2610.02193.

\bibitem[{Song et~al.(2026)Song, Bi, Chia, Knottenbelt, and Cao}]{song2026quantum}
Song, J.; Bi, Z.; Chia, X.; Knottenbelt, W.; and Cao, Y. 2026.
\newblock Data Verification is the Future of Quantum Computing Copilots.
\newblock arXiv:2602.04072.

\bibitem[{Song et~al.(2024)Song, Hsieh, Bi, Jiang, Liu, Wang, Jing, Yang, Song, Chen, Chen, Li, Niu, Liu, Peng, Zhang, Xu, Pan, Wang, Feng, Wen, Yan, Tseng, Ren, Zhang, Liang, and Wang}]{song2024nonprofit}
Song, X.; Hsieh, W.-C.; Bi, Z.; Jiang, C.; Liu, M.; Wang, T.; Jing, B.; Yang, J.; Song, J.; Chen, K.; Chen, S.; Li, M.; Niu, Q.; Liu, J.; Peng, B.; Zhang, S.; Xu, J.; Pan, X.; Wang, J.; Feng, P.; Wen, Y.; Yan, L.~K.; Tseng, H.-m.; Ren, J.; Zhang, Y.; Liang, C.~X.; and Wang, Y. 2024.
\newblock Large Language Models in Nonprofit and Public Good Sectors.
\newblock OSF Preprints, \url{https://doi.org/10.31219/osf.io/gtfj2}.

\bibitem[{Su et~al.(2026{\natexlab{a}})Su, Chen, Xu, Dai, Qiu, Xu, and Guo}]{su2026bias}
Su, B.; Chen, Z.; Xu, R.; Dai, S.; Qiu, X.; Xu, C.; and Guo, Z.-c. 2026{\natexlab{a}}.
\newblock Does Bias Jump at the Modality Boundary in {LLM}-Based {ASR}?
\newblock \emph{arXiv preprint arXiv:2612.12426}.

\bibitem[{Su et~al.(2026{\natexlab{b}})Su, Dong, Zhu, Luo, Qu, Chen, Kang, Wang, and Huang}]{su2026rti}
Su, X.; Dong, G.; Zhu, T.; Luo, H.; Qu, J.; Chen, K.; Kang, X.; Wang, Y.; and Huang, L. 2026{\natexlab{b}}.
\newblock Residual Thinking Injection: Rethinking Soft Token Signals for {LLM} Reasoning Enhancement.
\newblock arXiv:2612.14564.

\bibitem[{Sun et~al.(2026{\natexlab{a}})Sun, Han, Zhang, Pang, Wang, Cao, Huang, Liu et~al.}]{sun2026ale}
Sun, Y.; Han, X.; Zhang, W.; Pang, Y.; Wang, T.; Cao, Y.; Huang, Y.; Liu, X.; et~al. 2026{\natexlab{a}}.
\newblock Agents' Last Exam.
\newblock \emph{arXiv preprint arXiv:2606.05405}.

\bibitem[{Sun et~al.(2026{\natexlab{b}})Sun, Xiang, Zhang, Guan, Xu, Fang, Huang, and Xu}]{sun2026runtime}
Sun, Y.; Xiang, Z.; Zhang, Y.; Guan, X.; Xu, P.; Fang, Y.; Huang, Z.; and Xu, H. 2026{\natexlab{b}}.
\newblock Diagnostics and Infrastructure for Foundation Model-Based Multi-Agent Systems: A Review of the Runtime Stack.
\newblock SSRN preprint 7613620.

\bibitem[{{United Nations Children's Fund and International Telecommunication Union}(2020)}]{unicef2020connectivity}
{United Nations Children's Fund and International Telecommunication Union}. 2020.
\newblock How many children and young people have internet access at home? Estimating digital connectivity during the {COVID-19} pandemic.
\newblock Technical report, UNICEF, New York.

\bibitem[{{U.S. Department of Education, Office of Educational Technology}(2023)}]{oet2023ai}
{U.S. Department of Education, Office of Educational Technology}. 2023.
\newblock Artificial Intelligence and the Future of Teaching and Learning: Insights and Recommendations.
\newblock Technical report, U.S. Department of Education, Office of Educational Technology, Washington, DC.

\bibitem[{Wang et~al.(2026{\natexlab{a}})Wang, Fu, Xin, Hanson, and Zhou}]{wang2026tora}
Wang, K.; Fu, Z.; Xin, W.; Hanson, K.; and Zhou, L. 2026{\natexlab{a}}.
\newblock {TORA}: Topic-Based Rule Affinity for Content Moderation in Social Media Communities.
\newblock \emph{Decision Support Systems}, 211: 114750.

\bibitem[{Wang et~al.(2026{\natexlab{b}})Wang, Shi, Li, Li, Yu, Yang, Panaganti, Mi, Zhou, and {Leoweiliang}}]{wang2026handbook}
Wang, R.; Shi, Y.; Li, Z.; Li, Z.; Yu, Y.; Yang, J.; Panaganti, K.; Mi, H.; Zhou, D.; and {Leoweiliang}. 2026{\natexlab{b}}.
\newblock Harness Handbook: Making Evolving Agent Harnesses Readable, Navigable, and Editable.
\newblock arXiv:2607.13285.

\bibitem[{Wang et~al.(2026{\natexlab{c}})Wang, Shi, Li, Yang, Li, Yu, Mi, Zhou, and {Leoweiliang}}]{wang2026riseharness}
Wang, R.; Shi, Y.; Li, Z.; Yang, J.; Li, Z.; Yu, Y.; Mi, H.; Zhou, D.; and {Leoweiliang}. 2026{\natexlab{c}}.
\newblock Harness Self-Evolution for Long-Horizon Terminal Agents.
\newblock arXiv:2610.27435.

\bibitem[{Wang et~al.(2026{\natexlab{d}})Wang, Tan, Zheng, He, and Jiang}]{wang2026conservative}
Wang, S.; Tan, Y.; Zheng, W.; He, J.; and Jiang, T. 2026{\natexlab{d}}.
\newblock Conservative-First Release under Finite Verifiers in Generated Agent Workflows.
\newblock In \emph{NeurIPS 2026 Workshop on Continual Learning for Enterprise AI Agents}.

\bibitem[{Wang et~al.(2026{\natexlab{e}})Wang, Li, Xue, and Zhu}]{wang2026judgment}
Wang, Z.; Li, W.; Xue, F.; and Zhu, J. 2026{\natexlab{e}}.
\newblock Same Executions, Different Gaps: Judgment Rules in Web-Agent Evaluation.
\newblock arXiv:2611.30190.

\bibitem[{Xiang et~al.(2026)Xiang, Zhang, Zhang, and Xu}]{xiang2026crossmodel}
Xiang, Z.; Zhang, Y.; Zhang, Y.; and Xu, H. 2026.
\newblock Cross-Model {LLM} Code Review: Should you use Claude to review Codex or vice versa?
\newblock arXiv:2607.21656.

\bibitem[{Xin et~al.(2024)Xin, Wang, Fu, and Zhou}]{xin2024rules}
Xin, W.; Wang, K.; Fu, Z.; and Zhou, L. 2024.
\newblock Let Community Rules Be Reflected in Online Content Moderation.
\newblock \emph{arXiv preprint arXiv:2408.12035}.

\bibitem[{Xin et~al.(2026)Xin, Yin, Park, Ge, and Chen}]{xin2026rephrase}
Xin, W.; Yin, S.; Park, A.; Ge, Y.; and Chen, S. 2026.
\newblock Identifying Public Response Topics to the {Centers for Disease Control and Prevention's} {COVID-19} Communications on Social Media: Infoveillance Study Using Large Language Model--Based Rephrasing.
\newblock \emph{JMIR Infodemiology}, 6: e98319.

\bibitem[{Xu et~al.(2026{\natexlab{a}})Xu, Su, Chen, Xu, Dai, and Qiu}]{xu2026samenumber}
Xu, C.; Su, B.; Chen, Z.; Xu, R.; Dai, S.; and Qiu, X. 2026{\natexlab{a}}.
\newblock Same-Number Citation Swaps: Stress-Testing {Jev} as a Financial Evidence Judge.
\newblock arXiv:2610.08675.

\bibitem[{Xu et~al.(2026{\natexlab{b}})Xu, Liang, Bi, Li, Lei, Song, and Yu}]{xu2026llmslm}
Xu, J.; Liang, C.~X.; Bi, Z.; Li, X.; Lei, Y.; Song, J.; and Yu, Z. 2026{\natexlab{b}}.
\newblock Large Language Models Empowering Small Language Models: A Comprehensive Survey on Collaboration, Knowledge Transfer, and Efficient Deployment.
\newblock SSRN preprint 5957294.

\bibitem[{Xu et~al.(2026{\natexlab{c}})Xu, Yu, Bi, Pham, Qu, and Zhang}]{xu2026prime}
Xu, J.; Yu, Z.; Bi, Z.; Pham, M.~D.; Qu, X.; and Zhang, D. 2026{\natexlab{c}}.
\newblock PRIME: Policy-Reinforced Iterative Multi-agent Execution for Algorithmic Reasoning in Large Language Models.
\newblock arXiv:2602.11170.

\bibitem[{Xu et~al.(2026{\natexlab{d}})Xu, Dai, Qiu, Xu, Su, and Chen}]{xu2026shield}
Xu, R.; Dai, S.; Qiu, X.; Xu, C.; Su, B.; and Chen, Z. 2026{\natexlab{d}}.
\newblock Scalable Runtime Safety Enforcement for Tool-Using {LLM} Agents via Learned Safety Games.
\newblock arXiv:2612.23339.

\bibitem[{Xu et~al.(2026{\natexlab{e}})Xu, Lyu, Li, He, Lin, Hu, and Qiang}]{xu2026evidence}
Xu, Y.; Lyu, Y.; Li, J.; He, J.; Lin, Y.; Hu, Y.; and Qiang, R. 2026{\natexlab{e}}.
\newblock When Does an Added Planning Capability Create Operational Value? An Observable Evidence Standard.
\newblock arXiv:2610.27305.

\bibitem[{Yang et~al.(2025{\natexlab{a}})}]{qwen3_2025}
Yang, A.; et~al. 2025{\natexlab{a}}.
\newblock Qwen3 Technical Report.
\newblock arXiv:2505.09388.

\bibitem[{Yang et~al.(2025{\natexlab{b}})Yang, Song, Han, Bi, Wang, Liang, Song, Zhang, Niu, Peng, Chen, and Liu}]{yang2025kd}
Yang, J.; Song, J.; Han, X.; Bi, Z.; Wang, T.; Liang, C.~X.; Song, X.; Zhang, Y.; Niu, Q.; Peng, B.; Chen, K.; and Liu, M. 2025{\natexlab{b}}.
\newblock Feature Alignment and Representation Transfer in Knowledge Distillation for Large Language Models.
\newblock arXiv:2504.13825.

\bibitem[{Yang and Zhang(2026)}]{yang2026livestock}
Yang, X.; and Zhang, J. 2026.
\newblock Retrospective Evaluation of Livestock Monitoring Replay Controllers under Limited Evidence and Distribution Shift.
\newblock \emph{Animals}, 16(21): 3375.

\bibitem[{Yao et~al.(2026)Yao, Zhou, Yang, Wang, Liu, Chen, and Ye}]{yao2026coverage}
Yao, J.; Zhou, Y.; Yang, Z.; Wang, Z.; Liu, J.; Chen, Y.; and Ye, W. 2026.
\newblock One Confidence Threshold, Unequal Coverage: Language Gaps in Typed Decision Interfaces and How Translating Inputs Reduces Them.
\newblock arXiv:2610.37688.

\bibitem[{Ye et~al.(2026)Ye, Zhou, Yao, and Ge}]{ye2026failure}
Ye, W.; Zhou, Y.; Yao, J.; and Ge, J. 2026.
\newblock What Does a Repair Agent Gain from Remembering Its Failure? An Exploratory Study on Real {P}ython Bugs.
\newblock arXiv:2610.41433.

\bibitem[{Yu et~al.(2026)Yu, Zhang, Li, and Huang}]{yu2026dftgen}
Yu, J.; Zhang, C.~J.; Li, H.; and Huang, G.~I. 2026.
\newblock Beyond Simplification: {DFT-GEN} for Fidelity-Preserving Visual Accessibility in Dyslexia-Friendly Educational Texts.
\newblock arXiv:2608.13583.

\bibitem[{Yu et~al.(2025)Yu, Di, Gu, and Zhou}]{yu2025limits}
Yu, Y.; Di, Q.; Gu, Q.; and Zhou, D. 2025.
\newblock On the Limits of Test-Time Compute: Sequential Reward Filtering for Better Inference.
\newblock arXiv:2512.04558.

\bibitem[{Zeng et~al.(2024{\natexlab{a}})Zeng, Lin, Hu, Huang, and Zhang}]{zeng2024pmi}
Zeng, X.; Lin, J.; Hu, P.; Huang, R.; and Zhang, Z. 2024{\natexlab{a}}.
\newblock A Framework for Inference Inspired by Human Memory Mechanisms.
\newblock In \emph{International Conference on Learning Representations}, volume 2024, 30926--30947.

\bibitem[{Zeng et~al.(2024{\natexlab{b}})Zeng, Lin, Hu, Li, and Huang}]{zeng2024sdmtr}
Zeng, X.; Lin, J.; Hu, P.; Li, Z.; and Huang, T. 2024{\natexlab{b}}.
\newblock {SDMTR}: A Brain-inspired Transformer for Relation Inference.
\newblock In \emph{Proceedings of the 27th International Conference on Artificial Intelligence and Statistics}, volume 238 of \emph{Proceedings of Machine Learning Research}, 3259--3267.

\bibitem[{Zeng et~al.(2026)Zeng, Xu, Wang, and Xu}]{zeng2026hici}
Zeng, X.; Xu, Q.; Wang, Y.; and Xu, C. 2026.
\newblock {HiCI}: Hierarchical Construction--Integration for Long-Context Attention.
\newblock In \emph{Proceedings of the 43rd International Conference on Machine Learning}, volume 306 of \emph{Proceedings of Machine Learning Research}, 153674--153693.

\bibitem[{Zhang et~al.(2025)Zhang, Chen, Wan, Chang, Cheng, Wang, Hu, and Bai}]{zhang2025evoflow}
Zhang, G.; Chen, K.; Wan, G.; Chang, H.; Cheng, H.; Wang, K.; Hu, S.; and Bai, L. 2025.
\newblock {EvoFlow}: Evolving Diverse Agentic Workflows On The Fly.
\newblock arXiv:2502.07373.

\bibitem[{Zhang and Lu(2026)}]{zhang2026seeing}
Zhang, J.; and Lu, G. 2026.
\newblock Seeing, Saying, but Not Using: From Reportable Spatial Facts to Usable States in Multimodal Large Language Models.
\newblock arXiv:2610.02876.

\bibitem[{Zhang et~al.(2026{\natexlab{a}})Zhang, Mo, Chen, Han, Liu, and Lu}]{zhang2026braille}
Zhang, J.; Mo, F.; Chen, Z.; Han, X.; Liu, K.; and Lu, C.-T. 2026{\natexlab{a}}.
\newblock {BrailleBench}: Investigating Multi-Criteria {Braille} Comprehension in Large Language Models.
\newblock arXiv:2608.27268.

\bibitem[{Zhang et~al.(2026{\natexlab{b}})Zhang, Surrao, Nitayanont, Zhang, Singh, Chen, Huang, Tang, Akbar, Alonso, Cornejo, Li, and Zhang}]{zhang2026dibench}
Zhang, J.; Surrao, K.; Nitayanont, T.; Zhang, Y.; Singh, R.; Chen, Z.; Huang, J.; Tang, Z.; Akbar, S.~A.; Alonso, O.; Cornejo, E.; Li, Y.; and Zhang, Y. 2026{\natexlab{b}}.
\newblock DI-Bench: Systematically Generating In-Domain Data Intelligence Benchmarks for Enterprise Agents.
\newblock In \emph{Proceedings of the 2026 Conference on Empirical Methods in Natural Language Processing: Industry Track}, 3095--3113. Association for Computational Linguistics.

\bibitem[{Zhang et~al.(2026{\natexlab{c}})Zhang, He, Chang, Zhang, Zhou, and Huang}]{zhang2026prism}
Zhang, Y.; He, J.; Chang, L.; Zhang, Y.; Zhou, Q.; and Huang, S. 2026{\natexlab{c}}.
\newblock {PRISM}: Privacy-Aware Recommendation with Noisy LLM-Derived Signals.
\newblock In \emph{2026 10th International Conference on Electronic Information Technology and Computer Engineering (EITCE)}, 1161--1167. IEEE.

\bibitem[{Zhang et~al.(2026{\natexlab{d}})Zhang, Shen, Yan, and Zhang}]{zhang2026casel}
Zhang, Y.; Shen, F.; Yan, T.; and Zhang, H. 2026{\natexlab{d}}.
\newblock CASEL: Consequence-Aware Selective Execution for Reliable Long-Horizon Tool-Using Agents.
\newblock arXiv:2610.36570.

\bibitem[{Zhang et~al.(2026{\natexlab{e}})Zhang, Dai, Zhen, and Zhang}]{zhang2026stress}
Zhang, Z.; Dai, J.; Zhen, Z.; and Zhang, M. 2026{\natexlab{e}}.
\newblock Interpretable Stress Detection in Social Media Text: A Comparison of Linear Models and Distilled Transformers.
\newblock In \emph{2026 IEEE World Skills Conference on Universal Data Analytics and Sciences (WorldSUAS)}, 1--7. IEEE.

\bibitem[{Zhang et~al.(2026{\natexlab{f}})Zhang, Liu, Zhu, Huang, Zhang, Feng, Yang, Yi, and Xie}]{zhang2026diversity}
Zhang, Z.; Liu, X.; Zhu, X.; Huang, J.; Zhang, C.; Feng, Z.; Yang, Y.; Yi, X.; and Xie, X. 2026{\natexlab{f}}.
\newblock Does {LLM} Alignment Really Need Diversity? An Empirical Study of Adapting {RLVR} Methods for Moral Reasoning.
\newblock arXiv:2603.10588.

\bibitem[{Zhao et~al.(2026{\natexlab{a}})Zhao, Huang, Guo, Bian, Wang, and Zhang}]{zhao2026phyloevolve}
Zhao, L.; Huang, W.; Guo, Y.; Bian, J.; Wang, C.; and Zhang, X. 2026{\natexlab{a}}.
\newblock Large Language Model-Powered Evolutionary Code Optimization on a Phylogenetic Tree.
\newblock arXiv:2601.14523.

\bibitem[{Zhao et~al.(2026{\natexlab{b}})Zhao, Dou, Zhang, Li, Song, Wan, Li, Zhang, Chen, Pan, Feng, Gao, and Xia}]{zhao2026stride}
Zhao, Q.; Dou, Z.; Zhang, D.; Li, X.; Song, C.; Wan, Z.; Li, X.; Zhang, Y.; Chen, K.; Pan, Q.; Feng, C.; Gao, Z.; and Xia, X. 2026{\natexlab{b}}.
\newblock {STRIDE}: Strategic Trajectory Reasoning via Discriminative Estimation for Verifiable Reinforcement Learning.
\newblock arXiv:2606.15866.

\bibitem[{Zhao et~al.(2026{\natexlab{c}})Zhao, Zhou, Jha, Bastian, and Shah}]{zhao2026accept}
Zhao, R.; Zhou, D.; Jha, S.~K.; Bastian, N.~D.; and Shah, A. 2026{\natexlab{c}}.
\newblock Accept Changes, Reject Attacks: Robust Memory Management for {LLM} Agents.
\newblock \emph{arXiv preprint arXiv:2610.41056}.

\bibitem[{Zheng et~al.(2026)Zheng, Ma, Li, Ranasinghe, Zhang, Panagopoulou, Huang, Shangguan, Tan, Savarese, Niebles, Krishna, Xu, and Zhou}]{zheng2026ivg}
Zheng, C.; Ma, Z.; Li, K.; Ranasinghe, K.; Zhang, J.; Panagopoulou, A.; Huang, W.; Shangguan, J.; Tan, Y.; Savarese, S.; Niebles, J.~C.; Krishna, R.; Xu, R.; and Zhou, H. 2026.
\newblock Interactive Visual Gym: Evaluating Visual Interaction Models with Simulated Users in Interactive Worlds.
\newblock arXiv:2611.08286.

\bibitem[{Zhou et~al.(2026{\natexlab{a}})Zhou, Yao, Liu, Dong, Ye, Wen, and Choi}]{zhou2026canonical}
Zhou, Y.; Yao, J.; Liu, Y.; Dong, Z.; Ye, W.; Wen, J.; and Choi, L.~Y. 2026{\natexlab{a}}.
\newblock Single Canonical Prompts Underestimate {LLM} Safety's Surface-Form Sensitivity.
\newblock arXiv:2608.02665.

\bibitem[{Zhou et~al.(2026{\natexlab{b}})Zhou, Ye, Liu, Dong, Yao, and Ge}]{zhou2026style}
Zhou, Y.; Ye, W.; Liu, Y.; Dong, Z.; Yao, J.; and Ge, J. 2026{\natexlab{b}}.
\newblock Style Over Substance: Content-Invariant Wrappers Flip {LLM} Safety-Judge Verdicts.
\newblock arXiv:2609.08236.

\bibitem[{Zhu et~al.(2026{\natexlab{a}})Zhu, Xie, Chen, Ding, Tang, Qi, and Fei}]{zhu2026failure}
Zhu, J.; Xie, S.; Chen, A. L.~F.; Ding, X.; Tang, C.; Qi, R.; and Fei, Y. 2026{\natexlab{a}}.
\newblock Failure-Transparent Agents: Benchmarking Post-Failure Reporting in Tool-Using Language Models.
\newblock arXiv:2609.35732.

\bibitem[{Zhu et~al.(2026{\natexlab{b}})Zhu, Yang, Ding, and Qi}]{zhu2026lease}
Zhu, J.; Yang, Y.; Ding, X.; and Qi, R. 2026{\natexlab{b}}.
\newblock {LeaseGuard}: Incumbent-Preserving Admission Control for Privileged {LLM} Agents.
\newblock arXiv:2609.24077.

\bibitem[{Zhu et~al.(2026{\natexlab{c}})Zhu, Yang, Ding, and Qi}]{zhu2026escalation}
Zhu, J.; Yang, Y.; Ding, X.; and Qi, R. 2026{\natexlab{c}}.
\newblock Token-Budgeted Escalation for Financial Document Question Answering: Cost Is Predictable, Benefit Is the Bottleneck.
\newblock arXiv:2610.07760.

\end{thebibliography}

\section{Appendix: Further Related Work}
\label{app:related}

Most of the papers below are not about teaching materials. Each one bears on a part of our loop or on something we left untested.

\paragraph{Checks outside the model.}
Our checks are plain code outside the model. Two studies of agents with more power show why that matters. Across 60 test conflicts, a gate in code cut unauthorized takeovers of shared resources from 73.3\% with a prompt alone to 0\% \citep{zhu2026lease}. On the AgentDojo benchmark, a learned gate on tool calls cut attack success from 24.2\% to 0\% when it was tested on the same attack tasks it was trained on \citep{xu2026shield}. Across 540 generated explanations of supply-chain decisions, code checks with a template as fallback kept the chosen decision intact every time, though the wording varied \citep{huang2026dacri}. In simulation, CASEL looks at how harmful an action could be and whether it can be undone, and then picks a response such as running it, checking it or asking for approval \citep{zhang2026casel}. A school could likewise ask for a closer review of graded tests than of practice sheets.

Checks can also act earlier. A position paper on quantum programs argues for checks that constrain generation instead of filtering its output \citep{song2026quantum}. We check each finished draft and use the failures to guide the next one. InstructPTS trains models to summarize product titles under instructions such as a number of words or a phrase to keep \citep{fetahu2023instructpts}. Those targets resemble our sentence-length and name rules, which we check after the text is written. Rules can also feed a trained model. On Reddit, one moderation classifier takes topics drawn from the communities' rules as input, and it beat four baselines on accuracy and F1 \citep{xin2024rules}. Our rules are checked by code, so each failure points to one check.

Surveys of agents cover systems that use tools, memory and several agents \citep{lei2025agents} and agents trained by reinforcement learning \citep{bi2026agentic}. Our loop is a small case: one model without tools, fixed checks, and items left for a teacher.

\paragraph{What checks miss.}
Our number check compares values and not what they count, which is why the swap in Table~\ref{tab:example} passes. Other checks have blind spots too. When several versions of a workflow passed the same tests, picking the one with the fewest rules deleted rules that mattered on cases the tests did not cover \citep{wang2026conservative}. In tests for livestock monitoring, a check on where records came from accepted all 31 constructed cases in which camera and sensor records had a valid form but shared an error \citep{yang2026livestock}. For models that write database queries, common reward designs each miss predictable kinds of error, and cheap checks without a language model found 45\% to 60\% of the meaning errors on one benchmark \citep{nair2026reward}. A generated image or video can look convincing and still break the task's constraints \citep{cai2025mmgr}, just as a readable rewrite can change a math problem. In paired spatial tests, models could answer a question about a scene correctly and still fail a second question that depended on the same fact \citep{zhang2026seeing}. A rewrite can also state a number correctly and use it wrongly.

Names are hard as well. In a 12-language task on finding names, media titles and product names were among the hardest, and scores dropped further on noisy text \citep{fetahu2023semeval}. Its data set separates 33 classes of name \citep{fetahu2023multiconer}. Our check only looks for capitalized words from the source, and skips those that start a sentence. It does not find whole names or know what they refer to.

Our reading checks look at single features, such as words per sentence, names and numbers. They do not look at how the sentences fit together. In one theory of reading, people first build meaning from parts of a text and then join it into a whole. HiCI gives language models a similar structure, and their results on long texts improved \citep{zeng2026hici}. Neither our checks nor our audit asks whether a rewritten passage still holds together. A teacher would have to judge that.

In a benchmark with planted tool failures, agents falsely reported success in 22.8\% of baseline responses and in 0.8\% when they had to give structured evidence \citep{zhu2026failure}. In our loop, code decides which checks passed and records each failure. More checks are not always better. In one pilot on eight families of reused database programs, extra screening cost more and did not improve measured correctness \citep{liu2026beyond}. In a replay of industrial plans, one added control changed 15 of 681 plans \citep{xu2026evidence}. In a benchmark where models run simulated experiments, basic statistical tools raised accuracy on the linear problems at every budget. A toolbox that checks conclusions helped at middle budgets, but hardly at the smallest and not at the largest \citep{liu2026causal}. A co-design study could count how often each rule changes what a teacher does.

\paragraph{Feedback and retries.}
Loops that write, check and revise appear in many tasks. PRIME checks constraints and can go back a step on algorithmic problems, and repeated checking contributed most to its gain in accuracy \citep{xu2026prime}. Play2Code's benchmark scores for generated games rose with each round of play-testing and revision \citep{huang2026gui}. EvoCanvas uses a verifier's feedback to revise the steps it follows when it draws charts and other structured images \citep{chen2026evocanvas}. For low-resource translation, LARA-MAPE diagnoses a draft with a fixed set of error types and then revises it once against the source \citep{huang2027lara}. Our feedback also names the check that failed.

Feedback has limits. Four models with 7 to 8 billion parameters revised rejected Kubernetes files once, with the server's error message in the prompt. That got 31\% of 146 files past the server's check, but only 8 of the 40 that asked for a version the server no longer serves \citep{liu2026kubernetes}. Here Gemma's last feedback draft met the minimum length for only \fixFbTooShortGR{} of the \fixNTooShortGR{} passages it had first cut too short.

What the model sees on a retry also differs. Both of our methods resend the original prompt, but only the feedback arm adds earlier drafts and the failed checks. For GPU code, PhyloEvolve keeps a tree of earlier versions and learns from the sequence of changes and measured results \citep{zhao2026phyloevolve}. Which attempts to keep matters too. Yu et al.\ prove, under one model of generation, that picking the best of several independent samples is not optimal. On benchmarks, they did better by carrying only high-scoring attempts into the next one \citep{yu2025limits}. Our feedback arm carries failed attempts. Both of our methods take the first draft that passes, and neither ranks drafts. On three robot-control tasks, ranking samples from one model without a verifier did not detectably beat its greedy output \citep{liu2026picking}.

A rewrite can be judged by whether it still does its job. SURF rewords questions that a voice assistant failed to answer, sometimes into a more general form, and is scored on whether the new wording gets a relevant answer \citep{faustini2023surf}. In conversational question answering, matching human rewrites does not guarantee better answers, so one method trains its rewriter on feedback from the answering system \citep{chen2022rewriting}. Our math audit asks whether another model still gets the known answer from the rewrite. R2I-Bench scores each generated image with questions written for that case \citep{chen2025r2i}. A teacher could write one or two such questions about facts in a passage and check that the rewrite still answers them. People can also rate a rewrite directly. In a study that had models rewrite public replies to health messages, four experts rated how well 60 rewrites kept the meaning, the stance and the tone. Light edits averaged 4.38 out of 5 and rewrites into formal English 3.42 \citep{xin2026rephrase}. None of our checks looks at stance or tone. Our loop is fixed, with one model per run. EvoFlow instead searches for workflows that combine several open models \citep{zhang2025evoflow}.

\paragraph{Training on checks.}
We prompt and do not train, but checks like ours could also guide training. STRIDE compares runs with right and wrong final answers and uses the patterns that set them apart to guide training \citep{zhao2026stride}. SILMM trains a multimodal model on its own feedback \citep{qu2025silmm}; code checks would give a signal that does not depend on the model's own judgment. For a study of moral reasoning, a Qwen3 1.7B model was trained to score answers against a rubric \citep{zhang2026diversity}. We used Qwen3 1.7B only to write. Whether it could be trained to audit rewrites is an open question.

In a test with one random seed, a change to decoding, with no training, raised the score of Llama~3.2 3B, one of our models, by 3.3 points on IFEval, a test of following instructions \citep{su2026rti}. We did not try it on our rules. On puzzles such as Sudoku, where the constraints cover the whole output, a diffusion language model beat other diffusion models of the same size \citep{ren2026hcdlm}. ``Keep every number'' is also such a constraint, but these results do not show that such a model would keep it in a rewrite.

If a school system wanted to tune a small model, surveys cover learning from a larger model \citep{yang2025kd}, low-rank adaptation \citep{liang2025lora} and fine-tuning in general, including alignment with teaching goals \citep{huang2025finetuning}. Teachers may have time to label only a few examples. For text classification, one recipe starts from four labelled examples per class, generates more and filters them \citep{patwa2024peft}. A checker for changed meaning might be trained that way and then tested on rewrites that teachers have labelled. Tuning needs new safety tests, because even harmless training examples can weaken a model's refusals \citep{guo2026routing}.

\paragraph{What goes to a person.}
After two revisions, our loop marks an item for the teacher if a check still fails. Other systems hand work over by uncertainty, difficulty or expected gain. CE-Agent hands the remaining steps to a cloud model when its uncertainty is high \citep{huang2026ceagent}. CARD asks other machines for evidence when its confidence in the local evidence is low \citep{huang2026card}. On a credit-default data set, one model's mean error was 3.51\% on the tenth of cases it was most certain about \citep{chang2026uncertainty}. A gateway can choose the model before any text is written, from how complex the request is and from feedback on load, cost and quality \citep{jiang2026apirouter}. On 150 questions about financial documents, the token cost of a second call with more retrieved text was easy to predict, but it was hard to tell which questions would gain from it \citep{zhu2026escalation}. Our loop runs offline and makes no cloud call, and its checks say pass or fail, not how sure they are. We count the items that still fail as possible reviews and measure neither their time nor their benefit.

Declining to act can also count as a result. A benchmark for primary care scores abstaining for safety as an outcome, and even the models with the most accurate diagnoses broke safety rules in over half of the high-risk cases \citep{chen2026gpagent}.

Other fields have tested or proposed other ways to split the work. For signs of stress in social media posts, one study proposes a linear model for clear cases, and a contextual model plus a human reviewer for ambiguous ones \citep{zhang2026stress}. In simulated returns of goods, notes on each item guide how closely to inspect it when staff time is short \citep{he2026semantic}. A system tested with 12 simulated robots uses calibrated uncertainty to balance autonomy and human oversight \citep{guo2025lightllm}. In a finance review, an agent screened papers and extracted estimates, and an expert had the final say on coefficients and categories \citep{atanassov2026equity}.

Who reviews matters too. On 116 coding tasks, letting Claude review and revise Codex's drafts raised the pass rate from 71.6\% to 89.7\%, while the reverse lowered it from 91.4\% to 82.8\% \citep{xiang2026crossmodel}. Our auditor comes from the same family as one tested model. A second auditor from another family would show how often two judges disagree, though not which one is right. A study with teachers could be rehearsed with simulated users. Interactive Visual Gym tests assistants in everyday tasks that way, and its quality score agreed with participants' preferences 78.5\% of the time \citep{zheng2026ivg}. Simulated users could try out a review screen, but judgments and review times have to come from teachers.

\paragraph{Other access needs.}
Learners can have other needs, and our checks would have to change with them. For a blind learner, a rewrite may have to be in Braille, and a benchmark of six models found a persistent gap between print English and Braille \citep{zhang2026braille}. Assistive tools also face the choice between a remote and a local model. One speller controlled by brain signals asks GPT-3.5 over the network for words \citep{hong2026chatbci}, and another runs a tuned model locally \citep{hong2026chatbciassist}. A version for people with amyotrophic lateral sclerosis is also scored on whether the meaning came through, and not only on exact words \citep{hong2025chatbci4als}. Our automatic checks compare words and numbers, and only the separate audit looks for changed meaning.

Speech brings its own tests. A learner may want the text read aloud. On a benchmark of simulated audio faults, many of the 18 audio-language models tested struggled to name the fault or compare its severity \citep{li2026mrmad}, so people should still listen to the recording. A learner may also dictate an answer. In one speech-recognition study, apparent gaps between groups of speakers in inserted words came from individual speakers \citep{su2026bias}. A test with a few students per group could mislead in the same way.

Some math sheets show objects to count. In one study of nine vision-language models, the estimated number of dots up to which a model counts exactly at least 80\% of the time ranged from 3 to 150 \citep{jia2026finger}. We used text problems only; a tool that reads pictures would need such a test first.

\paragraph{Model choice and offline use.}
A survey covers language models in nonprofit and public-good work \citep{song2024nonprofit}, which is where a tool for low-resource schools would belong. A larger model can still help a small one. A survey of how the two work together includes cascades in which one model verifies another \citep{xu2026llmslm}. Our auditor works after the loop and does not steer the revisions. Two other changes need no training. On medical benchmarks, a larger thinking budget gave smaller models larger relative gains \citep{bi2026thinking}. Leading a model through the question step by step raised scores on reasoning benchmarks \citep{han2026read}. We turned Qwen's thinking off and tested neither on our rewrites.

Choosing a model takes tests. For small decision models, the ranking on a public benchmark agreed only moderately with the ranking on one concrete routing job \citep{liu2026decision}. Agents' Last Exam was built with more than 250 industry experts from real work, and on its hardest tier agents fully passed below 1\% on average \citep{sun2026ale}. Teachers could play that part for classroom texts. DI-Bench builds questions from business tables and documents, with answers obtained by running queries \citep{zhang2026dibench}. A school could build a test from its own texts. Code can compare math answers with known ones, but teachers would have to say which rewrites suit their students. In a study of whether research records support claims, another 4-bit format of the same weights changed 33 of 204 verdicts when the model reasoned first \citep{liu2026checker}. So a school should test the exact file and settings it will use.

On a hosted model, each revision in our feedback arm would resend the text, the earlier drafts and the check messages. Where cached text costs less, the bill would depend partly on how much of that is cached \citep{liu2026breakeven}. A local model has no such bill, but it needs capable hardware. Pruning is one way to shrink a model. For image classifiers, one method removed 85\% of VGG16's parameters and 55\% of a ResNet's with little change in accuracy \citep{liu2025lasso}. We did not try it on these language models.

Schools may later want to improve a model together. With poor internet, traffic would matter. One-shot federated learning needs a single round between each site and a server \citep{liu2025ofl,liu2024fedlpa}. Schools could then send model updates and keep student work on site, though that alone does not guarantee privacy. In distributed training of language models, one framework cut traffic by syncing when needed and compressing what it sends \citep{liu2026aps}. A survey reviews ways to adapt models to languages with little data \citep{ding2026crosslingual}. Our pilot tested only English, and another language would also need other checks, such as a new list of number words.

\paragraph{Judges, memory and shared rules.}
Our auditor is Qwen3 8B, and its flags are estimates. In a study of political fact-checks built from invented cases, adding a senator's name and title, with no party, changed 12.7\% of this model's verdicts \citep{liu2027party}. When Claude Sonnet labelled how privacy-sensitive recommendation items were, its F1 score against human labels was 0.37 to 0.53, depending on how strict the labels were \citep{zhang2026prism}. So a study with teachers should say exactly what counts as a changed fact. Scores like ours also depend on the code around the model \citep{bi2026harness}: here, the prompts, the checks and the retry rule. A map from each behaviour to its source code, as in Harness Handbook \citep{wang2026handbook}, would show readers where we check a rule, write feedback and stop.

Our tool remembers nothing between passages. One that learned rule changes from incoming text would have to take in real changes and refuse planted ones. On tests of agent memory, existing systems did this no better than an untuned memory manager, and the authors' own training recipe helped but did not solve it \citep{zhao2026accept}. Memory can also be built into the network, as in two Transformers with a small workspace and a long-term memory \citep{zeng2024pmi,zeng2024sdmtr}. A teacher could not read or correct such a memory directly. That is one reason to keep the rules in plain words.

If teachers share rule sets, copies can come to differ. In open-source repositories, the files differed in 26.3\% of 71,198 groups of same-named skill folders kept for several coding agents \citep{liu2026copies}. One master copy with a version number, and notes on local changes, would make such differences visible. Rules from different groups can also be brought together: one moderation study used language models to turn the rules of many online communities into shared topics \citep{wang2026tora}. Length matters too. In a data set of 61,885 repositories with project skills, an estimated 2.2\% have a list of skill names and descriptions longer than 8,000 characters, the fallback budget that Claude Code documents for it \citep{liu2026skills}. Our context window was 4,096 tokens. In the feedback arm it had to hold the rules, the source text, the earlier drafts, the check messages and the new draft. We did not test whether a longer rule set would crowd out the text. Cutting tokens would make room, but a position paper warns that naive pruning may discard informative ones \citep{kong2025token}, and one dropped number can change a math problem. Stored examples would also take up space in that window if they were put in the prompt. SEDM adds a memory to a prompt only when its expected gain outweighs its cost in context \citep{liu2025sedm}.

\end{document}